\documentclass[letterpaper,journal]{IEEEtran}
\usepackage{amsmath,amsthm,amsfonts,amssymb}
\usepackage{algorithmic}
\usepackage{algorithm}
\usepackage{array}
\usepackage[caption=false,font=scriptsize,labelfont=sf,textfont=sf]{subfig}
\usepackage{textcomp}
\usepackage{stfloats}
\usepackage{url}
\usepackage{graphicx}
\usepackage{cite}
\newtheorem{lem}{Lemma}
\newtheorem{theorem}{Theorem}
\newtheorem{remark}{Remark}
\newtheorem{assumption}{Assumption}
\newtheorem{proposition}{Proposition}
\newtheorem{corollary}{Corollary}
\newtheorem{problem}{Problem}

\usepackage[hidelinks]{hyperref}

\title{\LARGE \bf
Distributed Guidance for the Coordination of Fixed-Wing Drones on Elliptic Paths
}

\author{Diego Vela Calcerrada, Jes\'us Bautista Villar, Jos\'e Hinojosa Hidalgo,
and H\'ector Garc\'ia de Marina%
\thanks{This work is supported by the ERC Starting Grant \emph{iSwarm}
101076091.}%
\thanks{The authors are with the Institute of Mathematics (IMAG) and the
Department of Computer Engineering, Automation and Robotics at the University of
Granada, Spain (e-mail: \{dievela,jesusbv,josehinojosa,hgdemarina\}@ugr.es).}}

\begin{document}

\maketitle

\begin{abstract}
This paper addresses the distributed coordination of fixed-wing drones flying at
constant, and possibly heterogeneous, speeds along elliptic paths. Because such
platforms cruise at a speed fixed by their aerodynamics in order to be energy
efficient, the parametric velocity along the path---the quantity all agents must
share for a formation to be invariant---cannot be regulated by acting on the
speed itself. We regulate it instead by deforming the tracked path: an agent
running ahead of its neighbors is commanded to a larger radius, or to a larger
semi-axis, and therefore flies a longer lap, so that coordination is achieved
through heading control alone. This is realized within the Inverse-Kinematics
Guiding Vector Field framework, injecting the consensus law as a behavior that
reshapes the reference. We propose three actuation mechanisms---direct
regulation of the parametric velocity, radius modulation, and scaling of one or
both semi-axes of an ellipse---together with two saturated consensus laws on the
circle, formulated respectively on the Lie group and on its algebra, which trade
computational cost against the size of the region of attraction on circular
references and against freedom from undesired equilibria on elliptic ones. For
heterogeneous speeds, the resulting steady-state formation error is
characterized in closed form and shown to be either compensable by feedforward
or exploitable, so that the vector of cruise speeds parametrizes a family of
attainable formations. Outdoor flight experiments with a team of fixed-wing
drones validate the approach.
\end{abstract}


\section{Introduction}

\IEEEPARstart{F}{ixed-wing} drones are attractive for persistent missions such
as environmental monitoring, infrastructure inspection, precision agriculture,
and disaster response, because they generate lift aerodynamically and can even
glide with minimal propulsion, achieving endurances that multirotors cannot
match \cite{casbeer2006cooperative,phillips2004mechanics}. That same aerodynamic
nature, however, tightly couples airspeed and altitude: increasing speed
generates additional lift and the aircraft climbs, while descending accelerates
the aircraft and raises its airspeed. In cruise flight, the vehicle is therefore
well modelled as a planar unicycle moving at an essentially \emph{constant}
speed, whose only free control input is the heading rate
\cite{phillips2004mechanics}. Speed is not an actuator that a coordination layer
may use. This restriction is structural, and it rules out the bulk of the
formation-control toolbox, which prescribes relative positions, distances, or
bearings and regulates them by acting on the velocity vector
\cite{oh2015survey,zhao2018general}.

The restriction is particularly severe for coordination \emph{along} a common
path. To place a team at prescribed relative positions on a reference curve
and---more importantly---to \emph{keep} them there, the agents must agree on
their parametric positions and thereafter share a common parametric velocity. On
a circle of radius $r_0$ traversed at speed $s_i$, the parametric velocity is
$\dot\theta_i = s_i/r_0$: with $s_i$ fixed by the platform, the numerator is
unavailable. The observation on which this paper is built is that the
\emph{denominator} is not. A drone that runs ahead of its neighbors can be
commanded to track a slightly larger circle, flying a longer lap and letting the
others catch up; a drone that lags can be commanded to shrink its radius and
close the gap. The geometry of the tracked path thus becomes the actuation
channel through which parametric velocity is regulated, and---crucially---it is
reachable by heading control alone. This distinguishes the approach from the
classical constant-speed collective-motion literature
\cite{sepulchre2007stabilization}, where the coordination variable is the
heading itself and the resulting formations are relative equilibria of the
closed loop, rather than a pattern specified on a designer-chosen reference
path.

Guiding Vector Fields (GVFs) achieve path following without a time
parameterization of the reference
\cite{goncalves2010vector,kapitanyuk2017guiding}: the path is described as the
zero level set of an implicit function $\phi$, and the field combines a
tangential component with a converging component built from $\nabla\phi$
\cite{yao2021singularity}. The Inverse-Kinematics GVF (IK-GVF)
\cite{zhou2025inverse} refines this by prescribing the dynamics of the level-set
error $\phi_i$ directly and only then realizing them in the physical space, so
the transient response becomes a design choice rather than a by-product of the
path geometry.

The idea of coordinating constant-speed drones by acting on the geometry of the
tracked path originates in \cite{circularFormation}, where a consensus law
embedded in a classical GVF adjusts the radii of agents on a common circle. The
present paper is the mature development of that idea. Where
\cite{circularFormation} is restricted to circular paths, homogeneous speeds,
and a local stability certificate via linearization, we replace the
linearization by a Lyapunov certificate global on an explicitly characterized
region of attraction, extend the mechanism to elliptic references---where
non-constant curvature means a constant parametric velocity no longer
corresponds to uniform progress along the curve---and remove the
homogeneous-speed restriction, characterizing in closed form the formation that
heterogeneous speeds induce. Casting the consensus law as an IK-GVF
\emph{behavior}, rather than embedding it in a classical GVF, is what makes this
possible: the level-set dynamics are prescribed directly, so the effect of the
consensus action on the parametric velocity is designed rather than inherited
from the geometry.

The rest of the coordination literature shares a common structural assumption
that our approach relaxes: either the reference geometry is common to the team
and fixed in advance, with coordination realized as motion \emph{on} it
\cite{xu2025distoscformation,yao2023guiding,hu2023spontaneous}, or, in
coordinated path following, synchronization is achieved by commanding the
along-path \emph{speed} of each vehicle
\cite{ghabcheloo2009coordinated,aguiar2007trajectory,kaminer2007coordinated,%
xargay2013time}---precisely
the actuator that cruise flight denies us. The same remark applies to symmetric
formations around closed loops \cite{paley2008stabilization}, whose patterns are
relative equilibria of the heading dynamics rather than configurations specified
on a chosen reference curve. Here, by contrast, each agent tracks its own
continuously deformed reference, and which member of the resulting family it
settles on is an outcome of the interaction rather than an assignment.
Heterogeneous speeds are not a corner case for a fleet of fixed-wing aircraft:
airframe-to-airframe variation, payload differences, and wind make them the
norm, and under a proportional consensus law they do not rendezvous. We
characterize in closed form the steady-state formation error they induce,
available either for cancellation by a feedforward term or for exploitation,
with the vector of cruise speeds parametrizing a family of attainable
formations.

The contributions of this paper are as follows:
\begin{itemize}
	\item We formulate the coordination of constant-speed fixed-wing drones as the
	regulation of parametric velocity through deformation of the tracked path,
	realized as a behavior within the IK-GVF framework \cite{zhou2025inverse}. This
	yields heading-only coordination on a platform that cannot actuate speed.
	\item We propose three such behaviors---direct regulation of the parametric
	velocity, modulation of the radius of a circular path, and scaling of either or
	both semi-axes of an elliptic path---and establish convergence for each,
	requiring for the elliptic case an analysis of the parametric velocity averaged
	over one lap.
	\item We give two consensus laws on $S^1$, on the Lie group and on its algebra,
	following the geometric treatment of consensus on nonlinear spaces
	\cite{sarlette2009consensus,sepulchre2011consensus}, and characterize their
	trade-off between computational cost and size of the region of attraction. Both
	are saturated to preserve forward parametric progress and confine the team to a
	bounded airspace, and both run onboard microcontroller-class autopilot
	hardware.
	\item We characterize in closed form the steady-state formation error induced
	by heterogeneous speeds, and show it can be compensated by feedforward or
	exploited: the vector of cruise speeds parametrizes a family of attainable
	formations, so transitions between formations are induced by speed changes
	alone.
	\item We give a design procedure executed entirely offline, fixing the cruising
	speed, saturation limits and airspace footprint from the gains, the reference
	geometry and the engagement tolerance alone. The resulting speed condition
	guarantees smooth operation rather than convergence: violating it costs
	regularity of the commanded heading rate, not the coordination objective.
	\item We validate the complete scheme in outdoor flight with a team of
	fixed-wing aircraft running the controllers onboard, under real wind
	conditions.
\end{itemize}

The remainder of this paper is organized as follows.
Section~\ref{sec:preliminaries} introduces the notation, the guidance dynamics,
the elliptic reference, and the formation objective on $S^1$. Section~\ref{sec:
tools} reviews the GVF and IK-GVF machinery and the consensus laws.
Section~\ref{sec:guidance} develops the distributed guidance laws for the
circular and elliptic cases and analyzes the effect of heterogeneous speeds.
Section~\ref{sec:experiments} reports outdoor flight results, and
Section~\ref{sec:conclusions} concludes.

\section{Preliminaries and problem formulation}
\label{sec:preliminaries}

\subsection{Graph Theory}
A graph $\mathcal{G}$ is defined by the node set $\mathcal{V}:=\{1,\cdots, N\}$,
and the ordered edge set
$\mathcal{E}\subseteq (\mathcal{V} \times \mathcal{V})$ codifies all the
bidirectional interaction between some pairs of nodes.
The neighbors set for the node $i$ is defined as $\mathcal{N}_i=\{j\in
\mathcal{V}| (i,j)\in\mathcal{E}\}$. Interactions are bidirectional, so
$\mathcal{G}$ is undirected and each interaction is represented by a single
edge; we fix once and for all an arbitrary orientation of each edge, writing
$\mathcal{E}=\{\mathcal{E}_k=(i_k,j_k)\}_{k=1}^{|\mathcal{E}|}$ with $i_k<j_k$,
which makes the edge representation unique. We define the incidence matrix $B
\in \mathbb{R}^{|\mathcal{V}|\times |\mathcal{E}|}$ as
$[B]_{ik} = +1$ if $i=i_k$, $-1$ if $i=j_k$, and $0$ otherwise. From the
incidence matrix we can define the Laplacian matrix $L := BB^\top \succeq 0$
with $1_{|\mathcal{V}|}$ being the eigenvector of $L$ for the only zero
eigenvalue when the network is connected \cite{bullo2018lectures}. The edge
Laplacian is defined as $L_e := B^\top B$ that is positive definite if the
undirected graph $\mathcal{G}$ does not contain any cycles, i.e., there is no
path whose beginning and end are the same node, and each edge can be traversed
in either direction but only once. The considered graphs in this paper satisfy
the following.
\begin{assumption}\label{ass: graph_without_cycles}
    The graph $\mathcal{G}$ is undirected, connected, and with no cycles.
\end{assumption}
Although Assumption \ref{ass: graph_without_cycles} may appear restrictive, it
is what removes the undesired equilibria of consensus on a closed curve. Indeed,
for an acyclic graph $\mathrm{Ker}(B)=\{0\}$, so the relative parametric
positions $\theta_{ij}$, $(i,j)\in\mathcal{E}$, form an independent set of
coordinates on $\mathbb{T}^{|\mathcal{E}|}$ and the only equilibrium of the
coordination subsystem compatible with the interaction structure is the
coordinated one. The results in this paper extend to graphs with cycles as well;
however, only local results can be obtained, since $\mathrm{Ker}(B)\neq\{0\}$
then hosts the \emph{twisted states} induced by the closed-path nature of the
ellipse \cite{sepulchre2011consensus,olfati2007consensus}. As well, we consider
only the cycle-free condition to maintain analytical clarity and focus on the
core ideas.

\subsection{Guidance dynamics}
We consider a distributed system consisting of $N \geq 2$ autonomous fixed-wing
drones on the plane. Each drone is referred to as the $i$-th drone as it is
uniquely associated to the node $i$ of $\mathcal{G}$, and any quantity
associated with that drone is represented with a subscript $i$, e.g., the 2D
position of the $i$-th robot is defined as $p_i := [{^xp}_i, {^yp}_i]^\top \in
\mathbb{R}^2$, and we stack the drone positions in $p\in\mathbb{R}^{2N}$ also
called \emph{deployment}. Each drone flies at a constant speed $s_i \in
\mathbb{R}_+$, and the considered dynamics for its guidance on the plane is
\begin{equation}\label{eq:dynamics}
  \begin{cases}
    \dot{p_i}(t)= R(\psi_i(t)) v_i \\
    \dot{\psi}_i(t) = \omega_i(t)
  \end{cases}, \forall i \in \mathcal{V}
\end{equation}
where $R(\psi_i) := \big[\begin{smallmatrix}
    \cos{\psi_i} & -\sin{\psi_i}\\
    \sin{\psi_i} & \cos{\psi_i}
\end{smallmatrix}\big] = e^{E\psi_i}$, $E := \big[\begin{smallmatrix}
  0 & -1\\
  1 & 0
\end{smallmatrix}\big]$, $\psi_i\in\mathbb{T}$ is the heading,
$v_i=[s_i,0]^\top\in\mathbb{R}^2$ is the (constant) forward velocity, and
$\omega_i\in\mathbb{R}$ is the heading rate serving as actuation. That is, the
guidance system is designed such that it generates an angular velocity to align
the drone's velocity with a guiding vector field, to be introduced later in
Section \ref{sec: tools}, that, if tracked correctly, steers the drones toward
the desired coordination. Note that how the drones track the generated angular
velocity depends on their respective controllers and dynamics---a regulation
that is outside the scope of this paper. Nonetheless, for flights near cruise
conditions, a bank angle under a coordinated turn is sufficient to generate the
commanded angular velocity \cite{phillips2004mechanics}.

\begin{remark}[Airspeed versus ground speed]\label{rem:airspeed}
The quantity $s_i$ in \eqref{eq:dynamics} is the ground speed, whereas it is the
\emph{airspeed} that is fixed by the aircraft's aerodynamics for efficient
cruise; the two coincide only in still air. Even a constant wind vector does not
preserve a constant ground speed along a closed path: as the heading sweeps
through all directions over one lap, the ground speed varies periodically with
the parametric position rather than staying fixed. Provided this variation is
fast compared with the consensus time constant, it is legitimately treated as a
constant mismatch across agents on the time scale of coordination, which is the
regime the heterogeneous-speed analysis of Section \ref{sec:circular} addresses
and to which the wind-induced mismatches in the experiments are attributed.
\end{remark}

\subsection{Elliptic Path}
We represent an arbitrary elliptic path both as a set, satisfying an implicit
equation, and as a parametric equation. All the formations will be with respect
to a reference elliptic path defined by the set $\mathcal{P} := \{ p \, | \,
\phi(p)=0\}$, where
{\small
\begin{align}\label{eq:ellipse_phi}
\phi(p) &= \frac{\big(({^xp} - {^xp}_c)\cos\alpha + ({^yp} -
{^yp}_c)\sin\alpha\big)^2}{a^2} \\
&\quad +\frac{\big(-({^xp} - {^xp}_c)\sin\alpha + ({^yp} -
{^yp}_c)\cos\alpha\big)^2}{b^2} - 1, \nonumber
\end{align}
}
being $p_c\in\mathbb{R}^2$ the center of the ellipse, $a,b > 0$ the semi-axes
length, and $\alpha\in\mathbb{T}$ the angle from the horizontal line to the
$a$-axis. Note that $\phi(p)$ is the implicit equation that describes the level
sets of the ellipse, with the zero-level set being the \emph{desired} elliptic
path. Note that $\mathcal{P}$ is non-empty and connected, and that $\phi(p)$ is
a quadratic polynomial, hence of class $\mathcal{C}^\infty$; this smoothness is
required later, since the heading controller of Section \ref{sec: tools}
differentiates the guiding vector field along the trajectory, which in turn
differentiates $\nabla\phi$. Therefore, considering the $i$-th drone, the value
$\phi_i := \phi(p_i)$ is a valid error signal for a path-following control law
based on guiding vector fields \cite{kapitanyuk2017guiding} since it encodes
both a metric and a sign/direction between the $i$-th drone and the reference or
zero-level-set path $\mathcal{P}$. Note also that $\nabla\phi(p)=0$ only at
$p=p_c$, i.e., only on the level set $\phi=-1$.

\begin{figure}
    \centering
    \includegraphics[width=0.8\linewidth]{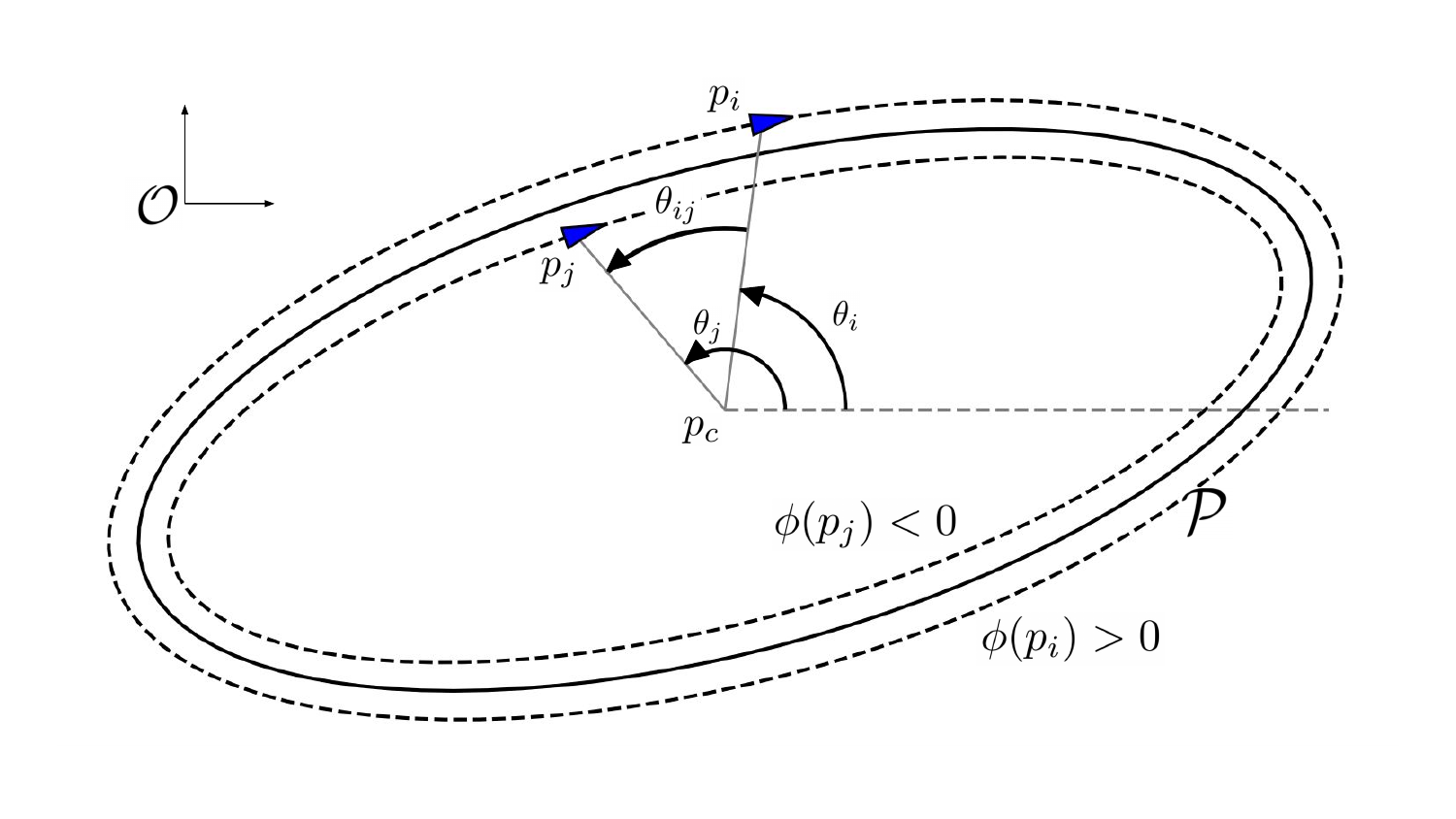}
    \caption{Illustration of the employed notation. The reference elliptic path
    is $\mathcal{P}$ whose corresponding level set $\phi$ is zero. Inside the
    ellipse the level set $\phi$ is negative and outside is positive. The
    parametric position of the $i$-th robot at the level set $\phi(p_i)$ is
    $\theta_i \in \mathbb{T}$, and the relative parametric position
    $\theta_{ij}\in \mathbb{T}$ can be defined uniquely regardless of the level
    sets $\phi(p_i)$ and $\phi(p_j)$.}
    \label{fig: ellipse}
\end{figure}

We also define the elliptic path conveniently by its parameterized form
as $\mathcal{P}_p : \theta \to g(\theta)$, where $\theta \in \mathbb{T} :=
[-\pi, \pi)$ is the \emph{eccentric anomaly} representing the parametric
position and
\begin{equation}
\label{eq:parametrizedElipse}
  g(\theta)= \begin{bmatrix}
    a \cos{\theta} \cos{\alpha} - b \sin{\theta} \sin{\alpha} \\
    a \cos{\theta} \sin{\alpha} + b \sin{\theta} \cos{\alpha}
  \end{bmatrix} + p_c.
\end{equation}
Note that $\theta$ is the eccentric anomaly and not the polar angle of
$g(\theta)-p_c$; the two coincide only for $a=b$. The distinction matters twice
over: the eccentric anomaly is what yields a parametric position independent of
the level set, as \eqref{eq:theta_map} below makes explicit, while the
non-constant relation between the two angles is what makes the parametric
velocity position-dependent on the ellipse.
The level set of $\phi$ at value $\phi_i\in(-1,+\infty)$ is itself an ellipse,
concentric with $\mathcal{P}$ and with the same orientation, whose semi-axes are
$a\sqrt{1+\phi_i}$ and $b\sqrt{1+\phi_i}$. Every level set is therefore a
uniform dilation of $\mathcal{P}$ about $p_c$, so that the following map is a
bijection between the robot's position at the level set $\phi_i$ and its
parametric position, consistent with \eqref{eq:parametrizedElipse},
\begin{equation}\label{eq:theta_map}
\theta_i =
\mathrm{atan2}\!\left(\frac{{^y}p_i-{^y}p_c}{b},\ %
\frac{{^x}p_i-{^x}p_c}{a}\right)
\in \mathbb{T},
\end{equation}
which is well defined for all $p_i\neq p_c$, i.e., for all $\phi_i>-1$. Note
that the dilation factor $\sqrt{1+\phi_i}$ is common to both arguments of
$\mathrm{atan2}(\cdot,\cdot)$ and therefore cancels; this is precisely why
$\theta_i$, and hence the relative parametric position $\theta_{ij}$, can be
defined unambiguously irrespective of the level sets on which the drones fly, as
illustrated in Figure \ref{fig: ellipse}. We also define the parametric velocity
as $\dot{\theta}_i := \frac{\mathrm{d} \theta_i}{\mathrm{dt}}$. It is this
dilation property, rather than any convexity of $\mathcal{P}$, that the
construction rests on: it holds whenever $\phi$ is built from a gauge of a set
star-shaped about $p_c$ with $\mathcal{C}^2$ boundary, a class that includes
non-convex references. We develop the framework for the ellipse, where the
resulting constants are available in closed form.

\subsection{The $S^1$ Lie group}
To encode the parametric position we introduce the complex \emph{phase} variable
$w=w_x+\iota w_y=e^{\iota\theta}$, which lies on the unit circle
\begin{equation}\nonumber
    S^1:=\{ w\in\mathbb{C}\ |\ |w|=1\},
\end{equation}
an abelian Lie group under complex multiplication,
$e^{\iota\theta_1}e^{\iota\theta_2}=e^{\iota(\theta_1+\theta_2)}$, whose Lie
algebra is the tangent space at the identity,
$\mathfrak{s}^1\cong\iota\mathbb{R}$. The exponential map $\iota\theta\mapsto
e^{\iota\theta}$ is surjective but not injective, so it admits no global
inverse; locally around the identity, i.e., on $U:=\{e^{\iota\theta}\in
S^1\,|\,\theta\in(-\pi,\pi)\}$, we define the logarithm map
\begin{equation}\label{eq:logmap}
    \mathrm{log}: U \to \iota\mathbb{R}, \quad w \mapsto \iota \,
    \mathrm{atan2}(w_y,w_x), \nonumber
\end{equation}
which identifies the group with its algebra. Globally
$S^1\cong\iota\mathbb{R}/2\pi\iota\mathbb{Z}$, so the algebra coordinate
$\theta$ parametrizes the circle modulo $2\pi$, and every use of $\mathrm{log}$
below carries an implicit branch condition that we make explicit where it
matters. For two robot positions $p_i$ and $p_j$ at arbitrary level sets
$\phi_i$ and $\phi_j$, their unique relative phase variable is
\begin{equation}\nonumber
    z_{ij}:=w_i  w_j^{-1},\quad \forall(i,j)\in\mathcal{E},
\end{equation}
and we stack them in $z\in (S^1)^{|\mathcal{E}|}$. The relative parametric
position follows as
\begin{equation}\label{eq:parametric_pos}
    \theta_{ij} := \mathrm{Im}\left(\mathrm{log}(z_{ij}) \right)
    \in\mathbb{T},\quad \forall(i,j)\in\mathcal{E},
\end{equation}
stacked in $z_\theta\in\mathbb{T}^{|\mathcal{E}|}$; all this notation is
illustrated in Figure \ref{fig: ellipse}. Seeking simplicity, throughout the
paper we consider a \emph{centered} and \emph{leveled} ellipse, i.e., $p_c = 0$
and $\alpha=0$ in \eqref{eq:parametrizedElipse}.

Finally, since the parametric positions live on $\mathbb{T}$, statements about
how spread the team is along the path must be made on the circle. For
$\theta\in\mathbb{T}^N$ we write
\begin{equation}\label{eq:diam}
\mathrm{diam}(\theta):=\min_{\vartheta\in\mathbb{T}}\ %
\Big(\max_{i\in\mathcal{V}}\varsigma_i
-\min_{i\in\mathcal{V}}\varsigma_i\Big),\quad
\varsigma_i:=\mathrm{Im}\,\mathrm{log}\big(e^{\iota(\theta_i-\vartheta)}\big),
\end{equation}
i.e., the length of the shortest arc of $S^1$ containing every $\theta_i$.
Whenever $\mathrm{diam}(\theta)<\pi$ the phases admit a lift to $\mathbb{R}$
that is unique up to a common multiple of $2\pi$, and $\mathrm{diam}$ then
coincides with $\max_i\theta_i-\min_i\theta_i$ evaluated on that lift; all the
arguments below are carried out on it.

\subsection{Formation design and problem formulation}
We call \emph{spatial configuration} to the following map $T_p$ that encodes
both relative parametric positions $z_\theta$ and level sets $\phi$, given the
deployment of the agents $p$
$$
	T_p: \mathbb{R}^{2N} \to \mathbb{T}^{|\mathcal{E}|} \times \mathbb{R}^N,
	\quad p \mapsto (z_\theta,\phi).
$$
The \emph{desired formation} $\digamma^* := (z_\theta^*,\phi^*)$ consists of the
stack of desired relative parametric positions $z_\theta^*
\in\mathbb{T}^{|\mathcal{E}|}$ and the stack of desired level sets
$\phi^*\in\mathbb{R}^N$. Therefore, the deployment $p$ is at the desired
formation when it lies in the set
$$
	\mathcal{F}:=\{ p \mid T_p(p)=\digamma^*\}.
$$
Indeed, to maintain the desired formation, every agent must both remain on its
assigned level set and share a common parametric velocity (not necessarily
constant), i.e., keeping $\mathcal{F}$ invariant requires $\dot\phi_i = 0$ and
$\dot{\theta}_i = \dot{\theta}^*(t) \in \mathbb{R}$ for all $i \in \mathcal{V}$;
the first condition freezes the level sets, the second preserves the relative
parametric positions. When all drones share the same speed $s_i = s^* \in
\mathbb{R}_+$, we consider the rendezvous objective $\digamma^* = (0,0)$, which
fulfills the equal parametric velocity condition when $p \in \mathcal{F}$. In
the case of heterogeneous speeds $s_i$ and $\mathcal{P}$ being a circle,
$\digamma^*$ yields a desired formation consisting of multiple $\phi_i^*$ where
all parametric velocities $\dot{\theta}_i$ are equal and constant---provided
$s_i$ is also constant---and $z_\theta^*$ is arbitrary but geometrically
feasible. Note that the desired formation is specified in the horizontal plane
only: the rendezvous objective $\digamma^*=(0,0)$ asks all drones to reach the
same point of $\mathcal{P}$, so that the vertical separation between vehicles is
what keeps the manoeuvre collision-free. When instead a formation with distinct
$\phi_i^*$ is commanded, the horizontal separation it induces is available in
closed form and can be checked offline, as Corollary \ref{cor:formation_family}
makes explicit.

\begin{problem}
\label{problem}
(\textit{Distributed guidance for the coordination of drones on elliptic paths})
Consider a team of $N$ fixed-wing drones with guidance dynamics given in
\eqref{eq:dynamics}, interacting over a communication graph $\mathcal{G}$ under
Assumption \ref{ass: graph_without_cycles}, and having $\mathcal{P}$ as a
reference elliptical path. Given a desired formation $\digamma^*$, find a
distributed controller $\omega_i$, i.e., one that relies solely on the drone's
own level-set error, and the relative states with respect to its neighbors, for
each $i$-th drone such that $\lim_{t\to\infty} p(t) \in \mathcal{F}$, i.e., $
    \lim_{t\to\infty} z_\theta(t) = z_\theta^*, \,
    \lim_{t\to\infty} \phi(t) = \phi^*$.
\end{problem}

To address Problem~\ref{problem}, we exploit the parametric velocity
$\dot{\theta}_i(t)$ as the main driver of the guidance actuation $\omega_i(t)$
in \eqref{eq:dynamics}. The results are organized along two axes: \emph{how} the
consensus discrepancy on $S^1$ is evaluated, and \emph{which} geometric
parameter is deformed to realize it. Section~\ref{sec:circular} begins with
circular references and homogeneous speeds, where the parametric velocity is
actuated linearly, proposing two consensus laws---on the Lie group $S^1$ and on
its algebra $\mathfrak{s}^1$---trading a single logarithm per node against a
more restrictive region of attraction versus one logarithm per neighbor with a
substantially larger one. Section~\ref{sec:nonlinParamSpeedControl} then retains
the second law for elliptic references, where non-constant curvature makes the
actuation position-dependent; convergence is recovered by averaging the
parametric velocity over one lap. Both cases take $z_\theta^*=0$.
Section~\ref{sec:circular} also relaxes the homogeneous-speed condition on
circular references: speed mismatches induce a structured steady-state error,
characterized in closed form as a function of the speed vector and interaction
graph, which can be cancelled by a feedforward term to restore rendezvous or
exploited directly---acting on a single $s_i$ moves the team from a rendezvous
to, e.g., an arrow shape, reshaping the formation in a purely reactive fashion
by traversing the equilibrium manifold parametrized by $s$.

\section{Guidance and Coordination Tools} \label{sec: tools}

\subsection{Coordination through the parametric velocity}\label{sec:
consensus_tool}
Consensus is sought here over the parametric position $\theta_i$ of each agent,
so as to preserve the invariance of the desired formation $\mathcal{F}$; the
standard single-integrator protocol $\dot
x_i=-\sum_{j\in\mathcal{N}_i}(x_i-x_j)$ \cite{bullo2018lectures} is the
template, and what follows adapts it to a state living on $S^1$ and to a
bounded, sign-constrained actuation. As shown in Section \ref{sec:guidance}, the
IK-GVF design of Section \ref{sec: ikgvf} renders the dynamics of the $i$-th
drone's parametric position, in the circular case, of the form
\begin{equation}\label{eq:param_speed_dyn}
\dot{\theta}_i=\dot\theta_i^* + u_{\theta_i},
\end{equation}
where $\dot\theta_i^*\in\mathbb{R}^+$ is the nominal parametric velocity of
drone $i$, ensuring forward progress along the path even in the absence of
consensus error, and $u_{\theta_i}$ is the consensus action to be designed. For
the generic elliptical case, the same control action $u_{\theta_i}$ is reused,
acting on an averaged version of \eqref{eq:param_speed_dyn}.

\subsection{Inverse Kinematics Guiding Vector Field for actuating on the
parametric velocity}\label{sec: ikgvf}
To actuate on the parametric velocity $\dot{\theta}_i$, we exploit Guiding
Vector Fields (GVF) \cite{kapitanyuk2017guiding}. The $i$-th drone generates a
reactive velocity field depending on the relative states $z_{ij}$,
$\theta_{ij}$, $j \in \mathcal{N}_i$, and on the reference path $\mathcal{P}$;
steering $\omega_i$ so that $\frac{\dot p_i}{s_i}$ in~\eqref{eq:dynamics} tracks
this field induces the appropriate relative parametric velocity, driving $p$
toward $\mathcal{F}$. Since the speeds $s_i$ are constant, this is achieved
through the heading $\psi_i$ alone.

Let us introduce how a classical GVF works in our setup. To follow a path
$\mathcal{P}$, a velocity field to be tracked consists of two components
\begin{equation}
\label{eq: gvf_classic}
f_i(p_i) := v_T(p_i) + v_C(p_i),
\end{equation}
where the convergence vector $v_C \in \mathbb{R}^2$ guides the robot toward a
desired level set of $\mathcal{P}$ and the tangential vector $v_T \in
\mathbb{R}^2$ guides motion along it \cite{kapitanyuk2017guiding}. Typically
$v_C(p_i) = -\phi_i(p_i) \nabla\phi_i(p_i)$, with $\phi_i$ signalling the
direction along the gradient to follow, and $v_T(p_i) = E \nabla\phi_i(p_i)$
with $E = R(\pi/2)$, which is always tangent to the corresponding level set of
$\mathcal{P}$.

The guiding vector field \eqref{eq: gvf_classic} can be extended following the
approach proposed in \cite{zhou2025inverse}, i.e., we introduce a behavior term
depending on relative parametric positions $z_\theta$ that is meant to regulate
the parametric velocity $\dot{\theta}$. We can write the new guiding vector
field as
\begin{align}
    f_i(p_i, z_\theta) &:= v_T(p_i) + v_C(p_i) + v_B(z_\theta) \nonumber \\
                 &:= v_T(p_i) + \frac{\nabla \phi_i}{\| \nabla \phi_i \|^2}
                 u_\phi(\phi_i, z_\theta), \label{eq: ikgvf}
\end{align}where the behavior term $v_B(z_\theta)\in\mathbb{R}^2$ is parallel to
the convergence velocity $v_C$, and both terms are gathered into the signal
$u_\phi(\phi_i, z_\theta) \in \mathbb{R}$.

The scaling by $\|\nabla\phi_i\|^{-2}$ in \eqref{eq: ikgvf} is what gives the
method its name. Since $\nabla\phi_i^\top v_T = \nabla\phi_i^\top E\nabla\phi_i
= 0$, the chain rule applied to $\dot p_i = f_i$ yields
\begin{equation}\label{eq:ik_identity}
    \dot\phi_i = \nabla\phi_i^\top f_i = u_\phi,
\end{equation}
that is, the level-set error behaves \emph{exactly} as the prescribed virtual
input, because $\nabla\phi_i/\|\nabla\phi_i\|^{2}=(\nabla\phi_i^\top)^{\dagger}$
is the Moore--Penrose pseudoinverse of the Jacobian of $p_i\mapsto\phi_i$, and
the second summand in \eqref{eq: ikgvf} is thus the minimum-norm physical
velocity realizing $u_\phi$. This distinguishes \eqref{eq: ikgvf} from a
classical gradient-based converging term such as $v_C=-\phi_i\nabla\phi_i$, for
which $\dot\phi_i$ is scaled by the geometry-dependent factor
$\|\nabla\phi_i\|^2$.

To match the speed $s_i$ of the $i$-th drone, we normalize \eqref{eq: ikgvf} so
that $\|f_i\| = s_i$ at all times. We refer to the resulting field as the
\textit{Inverse Kinematics Guiding Vector Field} (IK-GVF). Defining
$\beta(p_i,z_\theta) := v_C(p_i) + v_B(z_\theta)$, i.e., the minimum-norm term
identified above, which represents the combined normal correction and
behavior-induced action, the vector field is expressed as the piecewise function
\begin{equation}\label{eq:gvf_normalized}
    f_i(p_i, z_\theta) =
    \begin{cases}
        \alpha(p_i,z_\theta)\,\hat{v}_T(p_i) + \beta(p_i,z_\theta),
        & \|\beta(p_i,z_\theta)\| \leq s_i, \\
        s_i\,\hat{\beta}(p_i, z_\theta),
        & \|\beta(p_i,z_\theta)\| > s_i,
    \end{cases}
\end{equation}where $\alpha(p_i,z_\theta) = \sqrt{s_i^2 -
\|\beta(p_i,z_\theta)\|^2}$ ensures constant speed $s_i$ on the first piece of
\eqref{eq:gvf_normalized}. This holds because $\beta$ is parallel to
$\nabla\phi_i$ whereas $v_T = E\nabla\phi_i$ is orthogonal to it, so that
$\|\alpha\hat v_T+\beta\|^2 = \alpha^2+\|\beta\|^2 = s_i^2$. At the switching
surface $\|\beta\|=s_i$ the two pieces coincide, since $\alpha=0$ and $\beta =
s_i\hat\beta$; hence \eqref{eq:gvf_normalized} is continuous
\cite{zhou2025inverse}.

We denote the two operating regions by
\begin{align}
\Omega_{b,i} &:= \{p_i \mid \|\beta(p_i,z_\theta)\| \leq s_i\}, \nonumber \\
\Omega_{C,i} &:= \{p_i \mid \|\beta(p_i,z_\theta)\| > s_i\}. \nonumber
\end{align}
In $\Omega_{b,i}$ the first piece of \eqref{eq:gvf_normalized} realizes the
prescribed level-set dynamics exactly and allocates the remaining speed to the
tangential direction; this is the region where the desired formation behavior is
encoded. In $\Omega_{C,i}$ the requested correction exceeds the speed budget,
the full speed is assigned to $\hat\beta$, and the drone acquires the path along
a straight line at maximum admissible effort. Both regions share a structure
that will be used repeatedly: using $\nabla\phi_i^\top v_T = 0$ and
\eqref{eq:ik_identity},
\begin{equation}\label{eq:direction_preserving}
    \dot\phi_i = \rho_i\, u_\phi, \qquad
    \rho_i :=
    \min\left\{1,\ \frac{s_i}{\|\beta(p_i,z_\theta)\|}\right\}\in(0,1],
\end{equation}
that is, the speed saturation is \emph{direction preserving} in the level-set
space: it can only slow the level-set dynamics down, never reverse it. Every
convergence statement obtained for $\dot\phi_i=u_\phi$ therefore carries over to
the saturated regime with $u_\phi$ scaled by a positive factor; since $\rho_i$
is state-dependent, conclusions drawn from the \emph{sign} of $\dot\phi_i$---in
particular the forward invariance in Proposition
\ref{prop:no_switching}---transfer unchanged, whereas decay rates do so only up
to a lower bound on $\rho_i$. Proposition \ref{prop:no_switching} shows that,
under a checkable design condition, the closed loop remains in $\Omega_{b,i}$,
so that $\rho_i\equiv 1$.

The key contribution of this work lies in the design of $u_\phi(\phi_i,
z_\theta)$ in \eqref{eq: ikgvf}-\eqref{eq:gvf_normalized}, such that each drone
converges to its assigned relative position in the desired formation
$\mathcal{F}$ along the path $\mathcal{P}$. In particular, the desired formation
behavior is induced through the scalar control law
\begin{equation} \label{eq:u_phi}
    u_{\phi}(\phi_i, z_\theta) = -k_e \left( \phi_i - \gamma(z_\theta) \right) +
    \dot{\gamma}(z_\theta),
\end{equation}
where $k_e > 0$ is a control gain and $\gamma(z_\theta)$ defines a desired
level-set reference induced by the relative parametric configuration. The first
term enforces convergence of $\phi_i(t)$ to $\gamma(z_\theta(t))$, the second is
a feedforward accounting for the time variation of the reference. Since the
speeds $s_i$ are constant, each level set $\phi_i(p_i)$ is directly linked to a
parametric velocity $\dot\theta_i$, so the design of $\gamma(z_\theta)$ is what
determines how $\dot\theta_i$ changes.

The piecewise field \eqref{eq:gvf_normalized} is continuous but not continuously
differentiable across the switching surface $\|\beta\|=s_i$, since
$\partial\alpha/\partial\|\beta\| \to -\infty$ as $\|\beta\|\uparrow s_i$. This
matters because the heading controller of Section \ref{sec: alignment}
differentiates $f_i$ along the trajectory. Rather than smoothing the
field---which would sacrifice the straight-line path acquisition described
above---we show that the switching surface is never reached in closed loop,
provided the actuation is designed within the physical envelope of the aircraft.
We collect the two relevant constraints, which are natural requirements rather
than tuning preferences.

\begin{assumption}\label{ass:design}
The consensus action $u_{\theta_i}$ of \eqref{eq:param_speed_dyn} takes values
in a bounded interval $[\tau_l,\tau_h]$ with $\tau_l<0<\tau_h$, and these bounds
are such that, for every $u\in[\tau_l,\tau_h]$,
\begin{enumerate}
    \item[(i)] the deformed reference remains a non-degenerate closed path
    contained in the admissible airspace;
    \item[(ii)] the induced parametric velocity remains strictly positive, so
    that the aircraft is never asked to halt or to reverse its progress along
    the path.
\end{enumerate}
\end{assumption}

Both items are conditions on \emph{design constants}, verified offline, and
their explicit form depends on the actuation mechanism---$u_{\theta_i}$ is an
angular rate in Section \ref{sec:circular} and a length in Section
\ref{sec:nonlinParamSpeedControl}---so each section instantiates them for its
own parametrization. Item (ii) is why the saturation must be \emph{asymmetric}:
a fixed-wing drone can be slowed along the path but cannot fly backwards. Under
Assumption \ref{ass:design} the induced behavior and its derivative are bounded
along the closed loop, and we record the bounds in the \emph{signed} form
\begin{equation}\label{eq:gamma_bounds}
    \gamma_{\min}\leq\gamma_i\leq\gamma_{\max},\qquad
    |\dot\gamma_i|\leq\bar{\dot\gamma},
\end{equation}
and write $\bar\gamma:=\max\{|\gamma_{\min}|,\gamma_{\max}\}$ when only the
magnitude is needed. Keeping $\gamma_{\min}$ and $\gamma_{\max}$ separate is not
a refinement: a deformation that lengthens the lap and one that shortens it
produce level-set references of opposite sign and unequal size, so the symmetric
bound $\bar\gamma$ is strictly more conservative.

The analysis rests on the \emph{behavior error}
\begin{equation}\label{eq:egamma}
    e_{\gamma_i}:=\phi_i-\gamma_i ,\qquad \bar
    e_0:=\max_{i\in\mathcal{V}}\big|e_{\gamma_i}(0)\big| ,
\end{equation}
which, inside $\Omega_{b,i}$, obeys an autonomous dynamics. Indeed, combining
\eqref{eq:ik_identity} with \eqref{eq:u_phi},
\begin{equation}\label{eq:egamma_dyn}
    \dot e_{\gamma_i}=\dot\phi_i-\dot\gamma_i=\big[-k_e
    e_{\gamma_i}+\dot\gamma_i\big]-\dot\gamma_i=-k_e\,e_{\gamma_i},
\end{equation}
that is, the feedforward term of \eqref{eq:u_phi} cancels the motion of the
reference \emph{exactly}, and the behavior error decays monotonically at the
designed rate $k_e$ irrespective of how the consensus action deforms the path.
This is the pay-off of the inverse-kinematics construction, and it is what makes
the design conditions below depend on the initial excursion $\bar e_0$ alone
rather than on a worst case over the flight envelope.

\begin{proposition}\label{prop:no_switching}
Let Assumption \ref{ass:design} hold with the bounds \eqref{eq:gamma_bounds},
let $\bar e_0$ be as in \eqref{eq:egamma}, and define
\begin{equation}\label{eq:annulus_cond}
    \underline\phi:=\gamma_{\min}-\bar e_0 ,\qquad \bar\phi:=\gamma_{\max}+\bar
    e_0 .
\end{equation}
Assume the feasibility condition
\begin{equation}\label{eq:feasibility}
    \gamma_{\min}-\bar e_0>-1 ,
\end{equation}
so that $-1<\underline\phi\le\bar\phi$. Then the annulus $\Omega := \{p :
\underline\phi\leq\phi(p)\leq\bar\phi\}$ is compact and forward invariant,
$\nabla\phi$ is bounded away from zero on $\Omega$, i.e.,
$\|\nabla\phi(p)\|\geq\underline g>0$, and if the cruising speed satisfies
\begin{equation}\label{eq:speed_cond}
    s_i \;>\; \frac{k_e\,\bar e_0+\bar{\dot\gamma}}{\underline g} ,
\end{equation}
then $p_i(t)\in\Omega_{b,i}$ for all $t\geq0$: the second piece of
\eqref{eq:gvf_normalized} is never activated and $f_i$ is of class
$\mathcal{C}^\infty$ along the closed-loop trajectory.
\end{proposition}

\begin{proof}
Let
$T:=\sup\{t\geq0:\ p_i(\varsigma)\in\Omega_{b,i}\ \forall\varsigma\in[0,t]\}$.
On $[0,T)$ the first piece of \eqref{eq:gvf_normalized} is active, so
\eqref{eq:egamma_dyn} holds and $|e_{\gamma_i}(t)|\leq\bar e_0 e^{-k_et}\leq\bar
e_0$. Since $\phi_i=\gamma_i+e_{\gamma_i}$ and
$\gamma_{\min}\leq\gamma_i\leq\gamma_{\max}$ by \eqref{eq:gamma_bounds}, this
gives $\underline\phi\leq\phi_i(t)\leq\bar\phi$, i.e., $\Omega$ is forward
invariant on $[0,T)$. As $\underline\phi>-1$ by \eqref{eq:feasibility}, the
centre $p_c$---the only point where $\nabla\phi$ vanishes---is excluded from
$\Omega$, which is compact, so $\|\nabla\phi\|\geq\underline g>0$ on $\Omega$ by
continuity. Moreover $|u_\phi|=|-k_ee_{\gamma_i}+\dot\gamma_i|\leq k_e\bar
e_0+\bar{\dot\gamma}$, whence
$$
\|\beta\| = \frac{|u_\phi|}{\|\nabla\phi_i\|} \leq \frac{k_e\bar
e_0+\bar{\dot\gamma}}{\underline g} < s_i
$$
by \eqref{eq:speed_cond}. The trajectory could only leave $\Omega_{b,i}$ by
first attaining $\|\beta\|=s_i$, which the above inequality forbids; hence
$T=\infty$. On $\Omega_{b,i}$, $f_i$ is a composition of $\mathcal{C}^\infty$
functions with $\alpha>0$.
\end{proof}

Two features of Proposition \ref{prop:no_switching} are worth stressing. First,
\eqref{eq:feasibility} constrains only the saturation bounds, through
$\gamma_{\min}$, and the initial excursion; it is checked before anything else,
since it is what makes the annulus non-empty and keeps the centre $p_c$ out of
it. Second, and in contrast with a worst-case bound over the whole annulus, the
right-hand side of \eqref{eq:speed_cond} is governed by $\bar e_0$, which the
operator controls directly by engaging the guidance law once the team is
reasonably close to the reference. Condition \eqref{eq:speed_cond} then admits a
direct engineering reading: the drone must fly fast enough that the level-set
correction it is asked to perform fits within its speed budget. Together with
\eqref{eq:feasibility} it forms a design chain that is executed entirely
offline: once the actuation mechanism supplies $\gamma_{\min},\gamma_{\max}$ and
$\bar{\dot\gamma}$ as functions of the design constants,
\eqref{eq:annulus_cond}--\eqref{eq:feasibility} fix the annulus and hence
$\underline g$, and \eqref{eq:speed_cond} returns the required cruising speed
for a given engagement tolerance. No quantity in the chain is evaluated along a
trajectory. Each of the two mechanisms developed in Section \ref{sec:guidance}
supplies the three constants in closed form for its own parametrization.

The region $\Omega_{C,i}$ is not merely a technical nuisance to be excluded by
design. The next result shows that, should \eqref{eq:speed_cond} fail---for
instance because the guidance is engaged far from the reference---the closed
loop degrades gracefully: the level-set dynamics is slowed but never distorted,
and the coordination objective is unaffected.

\begin{proposition}\label{prop:outside}
Let Assumption \ref{ass:design} hold and suppose that \eqref{eq:speed_cond}
fails, so that the closed loop may enter $\Omega_{C,i}$. Define
\begin{align}
\bar\phi_\rho
&:=\max\Big\{\max_i\phi_i(0),\ %
\gamma_{\max}+\tfrac{\bar{\dot\gamma}}{k_e}\Big\},
\nonumber \\
\underline\phi_\rho
&:=\min\Big\{\min_i\phi_i(0),\ %
\gamma_{\min}-\tfrac{\bar{\dot\gamma}}{k_e}\Big\},
\label{eq:annulus_rho}
\end{align}
and assume $\underline\phi_\rho>-1$. Then
$\Omega_\rho:=\{p:\underline\phi_\rho\leq\phi(p)\leq\bar\phi_\rho\}$ is forward
invariant \emph{irrespective of} $\rho_i$, the scaling in
\eqref{eq:direction_preserving} admits on $\Omega_\rho$ a uniform lower bound
$\rho_i\geq\rho_{\min}>0$, and the closed-loop level-set dynamics reads
\begin{equation}\label{eq:scaled_levelset}
    \dot\phi_i = -\rho_i k_e\,e_{\gamma_i} + \rho_i\dot\gamma_i ,
\end{equation}
i.e., a time-varying positive scaling of the nominal dynamics. If in addition
$s_i\underline g_\rho>(1+\rho_{\min}^{-1})\bar{\dot\gamma}$, with $\underline
g_\rho>0$ the lower bound of $\|\nabla\phi\|$ on $\Omega_\rho$, then
$\Omega_{C,i}$ is left in finite time.
\end{proposition}

\begin{proof}
Because $\rho_i>0$ in \eqref{eq:direction_preserving}, the sign of $\dot\phi_i$
coincides with that of $u_\phi$. At $\phi_i=\bar\phi_\rho$ we have
$e_{\gamma_i}\geq\bar\phi_\rho-\gamma_{\max}\geq\bar{\dot\gamma}/k_e$, hence
$u_\phi=-k_ee_{\gamma_i}+\dot\gamma_i\leq0$, and symmetrically $u_\phi\geq0$ at
$\phi_i=\underline\phi_\rho$; therefore $\Omega_\rho$ is forward invariant and
the level values are bounded \emph{a priori}, without reference to $\rho_i$.
Since $\underline\phi_\rho>-1$ excludes $p_c$ and $\Omega_\rho$ is compact,
$\|\nabla\phi\|\geq\underline g_\rho>0$ there, and with
$\Delta_\rho:=\max\{\bar\phi_\rho-\gamma_{\min},\gamma_{\max}%
-\underline\phi_\rho\}$
we get $|u_\phi|\leq k_e\Delta_\rho+\bar{\dot\gamma}$ and
$\|\beta\|\leq(k_e\Delta_\rho+\bar{\dot\gamma})/\underline g_\rho$, so that
$$
\rho_i=\min\Big\{1,\frac{s_i}{\|\beta\|}\Big\}\ \geq\ %
\rho_{\min}:=\min\Big\{1,\ %
\frac{s_i\,\underline
g_\rho}{k_e\Delta_\rho+\bar{\dot\gamma}}\Big\}>0 .
$$
Expression \eqref{eq:scaled_levelset} follows from
\eqref{eq:direction_preserving} and \eqref{eq:u_phi}. For the last claim,
\eqref{eq:scaled_levelset} gives $\dot
e_{\gamma_i}=-\rho_ik_ee_{\gamma_i}+(\rho_i-1)\dot\gamma_i$ and, since
$\rho_i\in(0,1]$,
$$
\frac{\mathrm{d}}{\mathrm{d}t}|e_{\gamma_i}| \;\leq\;
-\rho_{\min}k_e|e_{\gamma_i}| + \bar{\dot\gamma},
$$
so $|e_{\gamma_i}|$ decreases whenever
$|e_{\gamma_i}|>\bar{\dot\gamma}/(\rho_{\min}k_e)$. Since
$\|\beta\|\leq(k_e|e_{\gamma_i}|+\bar{\dot\gamma})/\underline g_\rho$, the
trajectory satisfies $\|\beta\|<s_i$, i.e., returns to $\Omega_{b,i}$, once
$|e_{\gamma_i}|<(s_i\underline g_\rho-\bar{\dot\gamma})/k_e$, and the additional
hypothesis places this threshold strictly above
$\bar{\dot\gamma}/(\rho_{\min}k_e)$; the crossing therefore occurs in finite
time.
\end{proof}

Proposition \ref{prop:outside} is the counterpart of the direction-preserving
property \eqref{eq:direction_preserving}: since the saturation rescales the
level-set velocity by a positive factor bounded away from zero, and since
convergence of the coordination depends on the \emph{sign} rather than on the
magnitude of that velocity, the closed-loop analysis carries over
unchanged---this is the structure covered by consensus results with time-varying
nonnegative weights \cite{moreau2005stability,lin2007state}. Together with
Remark \ref{rem:integrable} below, this shows that operating outside
\eqref{eq:speed_cond} costs regularity but not correctness: the closed-loop
trajectory is a concatenation of smooth arcs joined continuously, and the
coordination objective is unaffected. Condition \eqref{eq:speed_cond} is
therefore a guarantee of \emph{smooth} operation rather than a prerequisite for
convergence.

\begin{remark}\label{rem:integrable}
When the switching surface is crossed, the loss of differentiability of $f_i$
remains harmless. Letting $\varrho(t):=s_i^2-\|\beta(t)\|^2$ vanish
transversally at some $t_c$, we have
$\varrho(t)\approx|\dot\varrho(t_c)||t-t_c|$, so that $\alpha\sim|t-t_c|^{1/2}$
and $\dot\alpha\sim|t-t_c|^{-1/2}$. The resulting singularity in the commanded
heading rate is therefore \emph{integrable}, $\omega_i\in L^1_{\mathrm{loc}}$,
so $\psi_i(t)=\psi_i(0)+\int_0^t\omega_i(\varsigma)\,\mathrm{d}\varsigma$
remains absolutely continuous and the closed loop admits a well-defined
Carath\'eodory solution through the crossing. Only the instantaneous commanded
rate is unbounded, and it can be filtered by the attitude loop of the vehicle.
\end{remark}

\subsection{Alignment of the drone with the IK-GVF}\label{sec: alignment}

In order to track the IK-GVF \eqref{eq:gvf_normalized}, the heading controller
proposed in \cite{xu2025distoscformation} is employed for \eqref{eq:dynamics}

\begin{equation}
\label{eq:heading_controller}
\begin{aligned}
\omega_i(t) =& k_n \sigma_i(\phi_i,z)\dot{p}_i(t) + \omega_{i, d}(t)
\\
=& \sigma_i(\phi_i,z)\left[ k_n \dot{p}_i(t) - \dot{f}_i(\phi_i, z) \right],
\end{aligned}
\end{equation}
where $\sigma_i = \frac{f_i^\top E}{s_i^2}$, $\omega_{i, d} = - \sigma_i
\dot{f}_i$ captures the variation of the designed vector field, and $k_n \in
\mathbb{R}^+$ is a positive constant gain to tune the convergence rate. For the
time variation of $f_i$, in $\Omega_{C,i}$,
\begin{equation}\label{eq:fdot_C}
\dot{f}_i = s_i\left( \frac{I_2}{\|\beta_i\|} -
\frac{\beta_i\beta_i^\top}{\|\beta_i\|^3} \right) \dot{\beta}_i,
\end{equation}
whereas in $\Omega_{b,i}$,
\begin{equation}\label{eq:fdot_b}
\dot{f}_i = \dot{\alpha}_i \hat{v}_{i,T} + \alpha_i \left(
\frac{I_2}{\|v_{i,T}\|} - \frac{v_{i,T}v_{i,T}^\top}{\|v_{i,T}\|^3} \right)
\dot{v}_{i,T} + \dot{\beta}_{i}.
\end{equation}
Writing $u_{i,C} := -k_e e_{\gamma_i}$ for the converging part of
\eqref{eq:u_phi}, so that $u_\phi = u_{i,C}+\dot\gamma_i$ and $\beta_i =
\zeta_i\,(u_{i,C}+\dot\gamma_i)$ with $\zeta_i =
\frac{\nabla\phi_i}{\|\nabla\phi_i\|^2}$, we obtain
$$\dot{\beta}_i = \dot{\zeta}_i \big(u_{i,C} + \dot{\gamma}_i\big) + \zeta_i
\big(\dot{u}_{i,C} + \ddot{\gamma}_i\big),$$
and, based on the Hessian matrix $H_{i,\phi}$ of $\phi$,
\begin{equation*}
\dot{\zeta}_i = \frac{H_{i,\phi}^\top \dot{p}_i - \zeta_i (\dot{p}_i^\top
H_{i,\phi} \nabla\phi_i + \nabla\phi_i^\top H_{i,\phi}^\top
f_i)}{\|\nabla\phi_i\|^2}.
\end{equation*}
Note that the computation of $\dot f_i$ requires $\ddot\gamma_i$, hence the
second derivative of the consensus action $u_{\theta_i}$; the consensus laws of
Section \ref{sec:guidance} must therefore be designed with this regularity in
mind, and both derivatives are supplied by a two-scalar exchange without
numerical differentiation. By Propositions \ref{prop:no_switching} and
\ref{prop:outside}, \eqref{eq:fdot_b} is the expression in the coordinated
regime while \eqref{eq:fdot_C} is only during path acquisition.

\section{Distributed Guidance}\label{sec:guidance}

In this section, we address Problem~\ref{problem} along the two axes announced
in Section \ref{sec:preliminaries}. All the results below are stated for the
coordination subsystem, i.e., assuming that the drones track the IK-GVF. This
concerns the heading error alone: even under exact tracking, $\dot p_i=f_i$, the
tangential speed available to the coordination is $\alpha_i\leq s_i$ by
\eqref{eq:gvf_normalized}, since the field itself allocates part of the speed
budget to the level-set correction. The following lemma makes precise the sense
in which the assumption is legitimate and collects both perturbation terms; it
is used implicitly in every proof of this section.

\begin{lem}[Cascade structure]\label{lem:cascade}
Let Assumptions \ref{ass: graph_without_cycles} and \ref{ass:design} hold, let
the drones evolve in the compact annulus $\Omega$ of Proposition
\ref{prop:no_switching}, and let $e_{\psi_i}:=\psi_i-\psi_i^{f}$ denote the
heading error with respect to the direction of $f_i$. Then the closed loop has
the cascade
$$
e_{\psi_i} \;\longrightarrow\; e_{\gamma_i} \;\longrightarrow\; z_\theta ,
$$
in which:
\begin{enumerate}
    \item[(i)] under the heading controller \eqref{eq:heading_controller},
    $e_{\psi_i}\to0$ and the gain $k_n$ can be chosen so that the decay is
    locally exponential \cite[Theorem~2]{zhou2025inverse};
    \item[(ii)] the level-set error obeys $\dot\phi_i = \rho_i u_\phi + d_i$
    with $|d_i|\leq \|\nabla\phi_i\|\,s_i\,|e_{\psi_i}|$, since $\|\dot p_i -
    f_i\| = 2s_i|\sin(e_{\psi_i}/2)|\leq s_i|e_{\psi_i}|$; by
    \eqref{eq:egamma_dyn} this subsystem is exponentially stable with rate
    $\rho_{\min}k_e$ and input $e_{\psi_i}$;
    \item[(iii)] the relative parametric positions obey $\dot z_\theta = B^\top
    u_\theta + B^\top\delta$, where the perturbation satisfies $|\delta_i|\leq
    c_1|e_{\gamma_i}| + c_2|e_{\psi_i}| + c_3\|z_\theta\|^2$ for constants
    $c_1,c_2,c_3>0$ depending on $\Omega$, on the reference geometry and on the
    gains. The last term arises because the level-set correction consumes part
    of the speed budget, so that the tangential speed actually available is
    $\nu_i\leq s_i$; being quadratic, it is $o(\|z_\theta\|)$ and therefore does
    not affect the local exponential stability of $z_\theta=0$.
\end{enumerate}
\end{lem}

\begin{proof}
Item (i) is \cite[Theorem~2]{zhou2025inverse} applied to the field
\eqref{eq:gvf_normalized}, which is well defined and, by Proposition
\ref{prop:no_switching}, of class $\mathcal{C}^\infty$ along the trajectory.
Item (ii) follows from the chain rule together with $\dot\phi_i =
\nabla\phi_i^\top\dot p_i = \nabla\phi_i^\top f_i + \nabla\phi_i^\top(\dot
p_i-f_i)$ and \eqref{eq:direction_preserving}. For item (iii), the parametric
position \eqref{eq:theta_map} is a $\mathcal{C}^\infty$ function of $p_i$ on
$\Omega$, which excludes $p_c$; hence $\dot\theta_i$ depends
Lipschitz-continuously on the level set actually occupied and on the velocity
actually flown, and the corresponding discrepancies with respect to the nominal
values \eqref{eq:param_speed_dyn} are bounded by $|e_{\gamma_i}|$ and
$|e_{\psi_i}|$, with constants obtained from the Lipschitz bounds on the compact
set $\Omega$. The third discrepancy is the ratio between the realized and the
nominal tangential speed. By \eqref{eq:gvf_normalized} the drone travels along
its level set at $\nu_i=\alpha_i=\sqrt{s_i^2-\|\beta_i\|^2}$, so that
$\tilde\rho_i:=\nu_i/s_i\in(0,1]$ and $1-\tilde\rho_i\leq\|\beta_i\|^2/s_i^2$.
By \eqref{eq:u_phi} and Proposition \ref{prop:no_switching},
$\|\beta_i\|\leq\big(k_e|e_{\gamma_i}|+|\dot\gamma_i|\big)/\underline g$, and
$\dot\gamma_i$ is bounded by the consensus disagreement. This contribution is
therefore quadratic in $|e_{\gamma_i}|$ and in $\|z_\theta\|$ and is absorbed
into $c_1$ and $c_3$. The argument uses only the normalization
\eqref{eq:gvf_normalized} and the level-set law \eqref{eq:u_phi}, and applies
verbatim to either actuation mechanism of this section.
\end{proof}

The perturbations of Lemma \ref{lem:cascade} are vanishing, so the coordination
results below, which are local, are unaffected provided the state does not leave
their region of attraction before the perturbations decay. Throughout this
section we therefore assume the cascade to be tuned accordingly, with the
attitude loop faster than the level-set loop and the latter faster than the
coordination, $k_n\gg k_e\gg k$, which is readily met in practice, where the
attitude loop of a fixed-wing aircraft operates at a bandwidth well above that
of the formation.

\subsection{Circular reference: actuation on the parametric
velocity}\label{sec:circular}
In order to control the parametric velocity $\dot{\theta}$ as in
\eqref{eq:param_speed_dyn}, we propose the two control laws $u_{\theta_i}$
announced in Section \ref{sec:preliminaries}, both taking $z_{\theta}^*=0$.
Unlike approaches that track desired inter-robot values $z_{ij}^*$, we later
realize a generic $\digamma^*=(z_\theta^*,\phi^*)$ by designing distinct
individual speeds $s_i$ in \eqref{eq:dynamics}.

For the first control law we evaluate the sum of relative parametric position
discrepancies. Since we operate on the Lie group, the discrepancy of edge
$(i,j)$ is obtained by multiplying the relative phase variable $z_{ij}$ by
$e^{-\iota\theta^*_{ij}}$, where $\theta^*_{ij}$ is the corresponding entry of
$z_\theta^*$. Because we start assuming $z_\theta^*=0$, each discrepancy reduces
to $z_{ij}$ itself, yielding the control law

\begin{equation}\label{eq:lie_consensus_law}
    u_{\theta_i}=\mathrm{sat}\!\left(-k\,\mathrm{Im}\left[ \log\!\left(
    \prod_{j\in\mathcal{N}_i} z_{ij}\right) \right]\right), \quad \forall
    i\in\mathcal{V},
\end{equation} where $k \in \mathbb{R}^+$ is the gain, and $\mathrm{sat}(\cdot)$
is the saturation function
\begin{equation}\label{eq:saturation}
\mathrm{sat}(s) := \min\big\{\tau_h,\ \max\{\tau_l,\ \kappa s\}\big\}
= \begin{cases}
\tau_h, & s \geq \tau_h/\kappa, \\[2pt]
\kappa s, & \tau_l/\kappa < s < \tau_h/\kappa, \\[2pt]
\tau_l, & s \leq \tau_l/\kappa,
\end{cases}
\end{equation}
 where $\tau_h$ and $\tau_l$ are the upper and lower bounds of the saturation
 with $\tau_l<0<\tau_h$, and $\kappa\in\mathbb{R}^+$ is the slope of the linear
 region, which tunes the reactivity of the consensus action independently of the
 actuation limits. The product of relative phase variables $z_{ij}$ lies in
 $S^1$ in \eqref{eq:lie_consensus_law}. Through the logarithmic map, we can
 obtain the total discrepancy codified in $\mathfrak{s}^1$, which is also a
 complex number with zero real part. Furthermore, thanks to the logarithmic map,
 the argument of the saturation in \eqref{eq:lie_consensus_law} is naturally
 bounded with symmetrical limits, i.e., it belongs to $[-k\pi,k\pi)$, and $k$
 sets the width of this symmetric interval.

The saturation \eqref{eq:saturation} then forces an asymmetric actuation
interval $[\tau_l,\tau_h]$ with $\tau_l<0<\tau_h$, as required by Assumption
\ref{ass:design}: preserving forward progress requires $\dot\theta_i>0$ in
\eqref{eq:param_speed_dyn}, and the admissible deformation of the reference is
bounded by the geometry and by the speed budget \eqref{eq:speed_cond}. Note that
the asymmetry is realized by placing the two breakpoints $\tau_l/\kappa$ and
$\tau_h/\kappa$ at different distances from the origin, rather than by shifting
the function vertically. This is essential: \eqref{eq:saturation} satisfies
$\mathrm{sat}(0)=0$ and $s\,\mathrm{sat}(s)>0$ for $s\neq0$, so that at
consensus the actuation vanishes, the reference is undeformed, and
$\gamma_i(t)\to0$. These same two properties make the function
$$V(\eta)=\sum_{i\in\mathcal{V}}
c_i\int_0^{\eta_i}\mathrm{sat}(\varsigma)\,\mathrm{d}\varsigma, \qquad c_i>0,$$
positive definite and radially unbounded; functions of this form are the
Lyapunov candidates used throughout Section \ref{sec:guidance}, with the weights
chosen in each case to match the structure of the corresponding consensus law.

\begin{remark}\label{rem:sat_corner}
The corners of \eqref{eq:saturation} at $s=\tau_{l}/\kappa,\tau_h/\kappa$
produce bounded jumps in $\omega_i$ through $\ddot\gamma_i$. Unlike the
switching surface of \eqref{eq:gvf_normalized} this is not a blow-up, so
$\psi_i$ stays absolutely continuous. If a continuous $\omega_i$ is preferred,
\eqref{eq:saturation} may be replaced by any $\mathcal{C}^2$ function with the
same two properties, e.g., $\tau_h\tanh(\kappa s/\tau_h)$ for $s\geq0$ and
$|\tau_l|\tanh(\kappa s/|\tau_l|)$ for $s<0$, without affecting the results
below.
\end{remark}

Let $\nu_i$ denote the \emph{realized} tangential speed of the $i$-th drone
along its current level set, i.e., the magnitude of the projection of $\dot p_i$
onto $\hat v_T(p_i)$; by \eqref{eq:gvf_normalized}, $\nu_i = \alpha_i$ in
$\Omega_{b,i}$, and $\nu_i\to s_i$ as the formation error vanishes. The nominal
parametric velocity associated with a circular path of radius $r_0$ is
$\dot{\theta}_i^* = s_i/r_0$, the value attained on $\mathcal{F}$, where
$\beta_i=0$ and hence $\nu_i=s_i$; therefore, for an arbitrary radius we can
write
\begin{equation}\label{eq:theta_dot_radius}\dot{\theta}_i=\frac{s_i}%
{r_0-\lambda_i(p_i,
u_{\theta_i})},
\end{equation}
where $\lambda_i(p_i, u_{\theta_i}) \in\mathbb{R}$ can be interpreted as the
radius deviation induced by the control input $u_{\theta_i}$. In particular,
using \eqref{eq:param_speed_dyn}, the actuation in the radius deviation from the
reference $r_0$ and its time derivative are given by
\begin{equation}\label{eq:a_for_parametricSpeed}
  \lambda_i = \frac{u_{\theta_i}r_0^2}{s_i+u_{\theta_i}r_0},\quad
  \dot{\lambda}_i = \frac{\dot u_{\theta_i}s_i r_0^2}{(r_0u_{\theta_i}+s_i)^2},
\end{equation}
where Assumption \ref{ass:design}(ii) guarantees $s_i+u_{\theta_i}r_0>0$, so
that \eqref{eq:a_for_parametricSpeed} is well defined, with
$$
\dot{u}_{\theta_i} =
\begin{cases}
-\,k\,\kappa\,c_i\displaystyle\sum_{j\in\mathcal{N}_i}(\dot{\theta}%
_i-\dot{\theta}_j),
& \tau_l < u_{\theta_i} < \tau_h, \\
0, & \text{otherwise,}
\end{cases}
$$
where $c_i=1$ for the group-based law \eqref{eq:lie_consensus_law} and
$c_i=1/|\mathcal{N}_i|$ for the algebra-based law \eqref{eq:consensus_law}
introduced below.
The cruising speed $s_i$, rather than the realized $\nu_i$, enters
\eqref{eq:theta_dot_radius}--\eqref{eq:a_for_parametricSpeed}: the deformed
radius is \emph{defined} so that \eqref{eq:param_speed_dyn} is exact on
$\mathcal{F}$, where the two coincide. This makes
\eqref{eq:a_for_parametricSpeed} an explicit function of $u_{\theta_i}$ alone,
so that $\ddot\gamma_i$ requires no derivative of $\nu_i$. Off $\mathcal{F}$ the
realized rate is $\tilde\rho_i(\dot\theta_i^*+u_{\theta_i})$ with
$\tilde\rho_i:=\nu_i/s_i=\sqrt{1-\|\beta_i\|^2/s_i^2}\in(0,1]$, a positive
scaling of the same nature as $\rho_i$ in \eqref{eq:direction_preserving},
available offline since the bound on $\|\beta_i\|$ in the proof of Proposition
\ref{prop:no_switching} gives
\begin{equation}\label{eq:epsilon_def}
    1-\frac{\nu_i}{s_i}\;\leq\;\frac{\|\beta_i\|^2}{s_i^2}\;\leq\;\varepsilon^2,
    \qquad
    \varepsilon:=\frac{k_e\bar e_0+\bar{\dot\gamma}}{\underline g\,s_i}<1,
\end{equation}
with $\varepsilon<1$ precisely by \eqref{eq:speed_cond}.

In the parametrization of this section $u_{\theta_i}$ is an angular rate, and
\eqref{eq:param_speed_dyn} gives $\dot\theta_i=s_i/r_0+u_{\theta_i}$. Assumption
\ref{ass:design} therefore reads
\begin{equation}\label{eq:assumption_circular}
    \mu:=\frac{|\tau_l|\,r_0}{\min_{i\in\mathcal{V}}s_i}<1,
    \qquad
    \frac{r_0}{1-\mu}\leq R_{\max},
\end{equation}
an inequality among design constants. The quantity $\mu\in(0,1)$ is the fraction
of nominal parametric velocity made available to the coordination, and
$R_{\max}$ is the radius of the admissible airspace. Note that the inner part of
Assumption \ref{ass:design}(i) is not restrictive here, since
$\lambda_i(\tau_h)=\tau_hr_0^2/(s_i+\tau_hr_0)<r_0$ for every $\tau_h>0$; the
binding constraint is the outer one, the deformed radius
$r_0+\bar\lambda_-=r_0/(1-\mu)$ attained at $u_{\theta_i}=\tau_l$.

To achieve the desired closed-loop behavior $\gamma(z_\theta)$ for the level-set
dynamics in the IK-GVF, \eqref{eq:u_phi} must satisfy
\begin{align}\label{eq:betaparametricSpeed}
u_{\phi}(\phi_i, z_\theta) \nonumber
&= -k_e \left( \phi_i - \gamma(z_\theta) \right) + \dot{\gamma}(z_\theta) \\
&= \dot{\gamma}_i(z_\theta)
- \frac{k_e}{r_0^2} \Bigg[
    {^x}p_{ic}^2
    + {^y}p_{ic}^2
    - (r_0 - \lambda_i)^2
\Bigg]
\end{align} where $p_{ic}=p_i-p_c$, and note that within the brackets is the
level-set expression of the circle with the accounted deviation radius
$r_0-\lambda_i$, consistently with \eqref{eq:a_for_parametricSpeed}. Solving
\eqref{eq:betaparametricSpeed} for $\gamma_i(z_\theta)$, we arrive at the
closed-loop behavior $\gamma(z_\theta)$ that each robot must follow, i.e.,
\begin{equation}\label{eq:gamma_paramSpeed}
  \gamma_i(z_\theta)=\frac{\lambda_i^2-2\lambda_ir_0}{r_0^2}, \quad
  \dot{\gamma}_i(z_\theta)=\frac{2\dot\lambda_i(\lambda_i-r_0)}{r_0^2}.
\end{equation}
Since $\lambda_i$ in \eqref{eq:a_for_parametricSpeed} is increasing in
$u_{\theta_i}$ and $\gamma_i=(1-\lambda_i/r_0)^2-1$ is decreasing in $\lambda_i$
for $\lambda_i<r_0$, the bounds \eqref{eq:gamma_bounds} are attained at the two
saturation breakpoints and are available in closed form. Writing
$\bar\lambda_-:=|\lambda_i(\tau_l)|$ and $\bar\lambda_+:=\lambda_i(\tau_h)$ for
the \emph{magnitudes} of the two extreme radius deviations---negative at
$\tau_l$, since the lap is lengthened, and positive at $\tau_h$---we obtain
\begin{equation}\label{eq:gamma_constants_circular}
\begin{aligned}
    \bar\lambda_-&=\frac{r_0\mu}{1-\mu},
    &\quad
    \bar\lambda_+&=\frac{\tau_hr_0^2}{s_i+\tau_hr_0},\\
    \gamma_{\max}&=\frac{1}{(1-\mu)^2}-1,
    &\quad
    \gamma_{\min}&=\Big(1-\frac{\bar\lambda_+}{r_0}\Big)^{\!2}-1,\\
    \bar{\dot\gamma}&=\frac{2\,\dot
    u_{\max}\,s_i\,(r_0+\bar\lambda_-)}{(s_i-|\tau_l|r_0)^2},
    &\quad
    \dot u_{\max}&=k\kappa(\tau_h-\tau_l),
\end{aligned}
\end{equation}
with $\mu$ as in \eqref{eq:assumption_circular}, and with $\dot u_{\max}$
multiplied by $\Delta=\max_i|\mathcal{N}_i|$ for the law
\eqref{eq:lie_consensus_law}, which carries no degree normalization. Note that
$\bar\lambda_+<r_0$ always, hence $\gamma_{\min}\in(-1,0)$, confirming for this
parametrization the asymmetry in \eqref{eq:gamma_bounds}, whereas
$\gamma_{\max}$ is governed by $\mu$ alone and grows without bound as $\mu\to1$.

\begin{remark}[Non-iterative design]\label{rem:design_circular}
Expressions \eqref{eq:gamma_constants_circular} make the offline design chain
\eqref{eq:feasibility}--\eqref{eq:speed_cond} explicit and non-iterative for the
circular case, provided the fractional authority $\mu$ is chosen \emph{before}
the speed. Indeed, $\gamma_{\max}$ depends on $\mu$ only, so
\eqref{eq:feasibility} and \eqref{eq:annulus_cond} fix $\bar\phi,\underline\phi$
and $\underline g=2\sqrt{1+\underline\phi}/r_0$ independently of $s_i$;
condition \eqref{eq:speed_cond} then returns the required cruising speed
directly, and the saturation bound follows as $|\tau_l|=\mu\,s_i/r_0$.
\end{remark}

\begin{theorem}\label{th:first}
Consider a team of $N$ fixed-wing agents with dynamics \eqref{eq:dynamics} and
homogeneous speeds, evolving along a circular path $\mathcal{P}$, under
Assumptions~\ref{ass: graph_without_cycles} and \ref{ass:design} and the
separation of time scales promoted by Lemma \ref{lem:cascade}. Let the control
law \eqref{eq:lie_consensus_law} be applied through
\eqref{eq:a_for_parametricSpeed} in order to construct $u_\phi$ in
\eqref{eq:betaparametricSpeed}, yielding the guiding vector field \eqref{eq:
ikgvf}--\eqref{eq:gvf_normalized}, and let each agent be driven by the heading
controller \eqref{eq:heading_controller}. If the initial parametric positions
satisfy
\begin{equation}\label{eq:ic_lie}
\mathrm{diam}\big(\theta(0)\big) \;<\; \frac{\pi}{\Delta},
\qquad \Delta:=\max_{i\in\mathcal{V}}|\mathcal{N}_i|,
\end{equation}
with $\mathrm{diam}(\cdot)$ the arc diameter \eqref{eq:diam},
then the headings align asymptotically with the vector field and the team
achieves asymptotic coordination, i.e., $\lim_{t \to \infty} z_\theta(t) = 0$
and $\lim_{t \to \infty} \phi(t) = 0$.
\end{theorem}

\begin{proof}
The proof proceeds in four steps: we first show that the initial condition
\eqref{eq:ic_lie} makes the closed loop admit a linear representation, then that
this representation remains valid for all time, then that the relative
parametric positions vanish, and finally that the level sets do.

\emph{Step 1: the closed loop is well represented on $\mathcal{D}$.} Both the
coordination variable and the control law are built from the logarithm map
\eqref{eq:logmap}, which wraps its argument into $[-\pi,\pi)$, so each requires
its own branch condition:
\begin{equation}\label{eq:branch_edge}
    z_\theta = B^\top\theta \, \Longleftarrow \, |\theta_i-\theta_j|<\pi,
    \ \forall (i,j)\in\mathcal{E},
\end{equation}
and
\begin{equation}\label{eq:branch_node}
    \mathrm{Im}\left[\log\left(\prod_{j\in\mathcal{N}_i} z_{ij}\right)\right] =
    \sum_{j\in\mathcal{N}_i}\theta_{ij} \, \Longleftarrow \,
    \Big|\sum_{j\in\mathcal{N}_i}\theta_{ij}\Big|<\pi, \ \forall
    i\in\mathcal{V},
\end{equation}
the second being what turns \eqref{eq:lie_consensus_law} into
$u_\theta=\mathrm{sat}(\eta)$ with $\eta:=-kBz_\theta$. Let
$$
\mathcal{D}:=\big\{\theta \,:\, \mathrm{diam}(\theta)<\pi/\Delta\big\},
$$
an open set containing $\theta(0)$ by hypothesis. On $\mathcal{D}$ both
conditions hold, since
$$
\Big|\sum_{j\in\mathcal{N}_i}\theta_{ij}\Big| \leq
\sum_{j\in\mathcal{N}_i}|\theta_i-\theta_j| \leq
|\mathcal{N}_i|\,\mathrm{diam}(\theta) \leq \Delta\,\mathrm{diam}(\theta) < \pi
,
$$
which also gives $|\theta_i-\theta_j|\leq\mathrm{diam}(\theta)<\pi$. Note that
the factor $\Delta$ in \eqref{eq:ic_lie} originates in \eqref{eq:branch_node}
alone.

\emph{Step 2: $\mathcal{D}$ is forward invariant.} Write
$\tilde\theta_i:=\theta_i-\int_0^t\dot\theta^*(\varsigma)\,\mathrm{d}\varsigma$,
so that by \eqref{eq:param_speed_dyn} and Step 1,
$\dot{\tilde\theta}_i=\mathrm{sat}\big(-k[Bz_\theta]_i\big)$ on $\mathcal{D}$.
For an agent attaining $\max_i\tilde\theta_i$ the argument of the saturation is
non-positive, and since $\mathrm{sat}(0)=0$ and $\mathrm{sat}(\cdot)$ is
nondecreasing, $\dot{\tilde\theta}_i\leq0$; symmetrically
$\dot{\tilde\theta}_i\geq0$ at the minimum. Hence
$\mathrm{diam}(\theta(t))=\mathrm{diam}(\tilde\theta(t))$ is non-increasing---as
elsewhere in this proof, for the nominal dynamics, the vanishing perturbation of
Lemma \ref{lem:cascade}(iii) being covered by the standing gain separation---the
trajectory cannot reach $\partial\mathcal{D}$, and the representation of Step 1
is valid for all $t\geq0$. The analysis below is therefore global on
$\mathcal{D}$. This invariance is a further consequence of the choice
$\mathrm{sat}(0)=0$ made after \eqref{eq:saturation}.

\emph{Step 3: $z_\theta(t)\to0$.} In compact form $\dot\theta =
\mathbf{1}_N\dot\theta^* + u_\theta$, so $\dot z_\theta = B^\top\dot\theta =
B^\top u_\theta$ because $B^\top\mathbf{1}_N=0$, and the auxiliary variable
$\eta=-kBz_\theta$ obeys
$$\dot{\eta}=-kB\dot{z}_\theta = -kBB^\top u_\theta = -kL\,\mathrm{sat}(\eta).$$
Take the Lyapunov function introduced after \eqref{eq:saturation} with unit
weights $c_i=1$,
$$
V(\eta) = \sum_{i=1}^N \int_0^{\eta_i} \mathrm{sat}(\varsigma)\,
\mathrm{d}\varsigma,
$$
whose derivative along the trajectories is
$$
\dot{V} = \mathrm{sat}(\eta)^\top \dot{\eta} = -k\, \mathrm{sat}(\eta)^\top L
\,\mathrm{sat}(\eta) \leq 0 ,
$$
since $L\succeq0$. By LaSalle's invariance principle the trajectory converges to
the largest invariant set contained in $\{\mathrm{sat}(\eta)=c\mathbf{1}_N,\,
c\in\mathbb{R}\}$. Because $\mathrm{sat}(\cdot)$ is monotone but not
\emph{strictly} so on its flat branches, this does not by itself give
$\eta\in\mathrm{span}(\mathbf{1}_N)$; we argue instead from
$\mathbf{1}_N^\top\eta = -k(\mathbf{1}_N^\top B)z_\theta = 0$. If $c>0$ then
$\mathrm{sat}(\eta_i)>0$, hence $\eta_i>0$ for every $i$ and
$\mathbf{1}_N^\top\eta>0$, a contradiction; the case $c<0$ is symmetric.
Therefore $c=0$, and since $\varsigma\,\mathrm{sat}(\varsigma)>0$ for
$\varsigma\neq0$ by \eqref{eq:saturation}, $\mathrm{sat}(\eta)=0\iff\eta=0$, so
$\eta(t)\to0$.

It remains to pass from $\eta$ to $z_\theta$. Since $\eta=-kBz_\theta$, we have
$\eta=0\iff z_\theta\in\mathrm{Ker}(B)$, and $\mathrm{Ker}(B)$ is the cycle
space of the graph. For graphs with cycles $\mathrm{Ker}(B)\neq\{0\}$, so
$\eta=0$ would not imply $z_\theta=0$; the corresponding nonzero equilibria are
the \emph{twisted states} \cite{sepulchre2011consensus}. Thus, by
Assumption~\ref{ass: graph_without_cycles} we know that for acyclic graphs
$\mathrm{Ker}(B)=\{0\}$, concluding that $z_\theta(t)\to 0$.

\emph{Step 4: $\phi(t)\to0$.} From \eqref{eq:direction_preserving} and
\eqref{eq:u_phi}, and using $\gamma_i=\gamma_i(z_\theta)$,
$$\dot\phi_i = \rho_i\big[-k_e\phi_i +
\big(k_e\gamma_i+\dot\gamma_i\big)\big],$$
an exponentially stable scalar system with rate $\rho_{\min}k_e$ driven by
$k_e\gamma_i+\dot\gamma_i$. By Step 3, $u_{\theta_i}(t)\to0$, hence
$\lambda_i(t)\to0$ and $\gamma_i(t)\to0$ by
\eqref{eq:a_for_parametricSpeed}--\eqref{eq:gamma_paramSpeed}; moreover $\dot
u_{\theta_i}\propto\sum_{j\in\mathcal{N}_i}(\dot\theta_i-\dot\theta_j)\to0$, so
$\dot\lambda_i(t)\to0$ and $\dot\gamma_i(t)\to0$. The input therefore vanishes
and the converging-input converging-state property of exponentially stable
systems yields $\phi(t)\to0$. Finally, the headings converge by Lemma
\ref{lem:cascade}(i), and the perturbations of Lemma
\ref{lem:cascade}(ii)--(iii) vanish asymptotically.
\end{proof}

For the second control law we follow the same idea, but, rather than multiplying
the relative phase variables $z_{ij}$ on the group as in
\eqref{eq:lie_consensus_law}, each $z_{ij}\in S^1$ can be lifted to the Lie
algebra $\mathfrak{s}^1$ through the logarithmic map, where $\log(z_{ij})$ is a
purely imaginary number. Since the algebra is a linear space, these
contributions add directly, resulting in
\begin{equation}\label{eq:consensus_law}
    u_{\theta_i} = \mathrm{sat}\!\left(- \frac{k}{|\mathcal{N}_i|}\, \mathrm{Im}
    \left[ \sum_{j\in\mathcal{N}_i} \log(z_{ij}) \right] \right), \quad \forall
    i\in\mathcal{V}.
\end{equation}

In this case, unlike the Lie group formulation, the argument of
$\mathrm{sat}(\cdot)$ is not naturally bounded. The normalization by
$|\mathcal{N}_i|$ restores the bound $[-k\pi,k\pi)$, keeping the input on the
same scale regardless of the network size. As in \eqref{eq:lie_consensus_law},
$\mathrm{sat}(\cdot)$ decouples reactivity from the actuation limits and allows
the asymmetric range $\tau_l<0<\tau_h$. In compact form,
\eqref{eq:consensus_law} reads $u_\theta=\mathrm{sat}\big(-kGBz_\theta\big)$,
where
\begin{equation}\label{eq:G_matrix}
G := \mathrm{diag}\big(1/|\mathcal{N}_1|,\ \ldots,\ 1/|\mathcal{N}_N|\big)\succ0
\end{equation}
collects the degree normalizations. The matrix $G$ recurs throughout the
remainder of this section, both in the Lyapunov analysis, where the weights
$c_i$ introduced after \eqref{eq:saturation} are taken as
$c_i=G_{ii}^{-1}=|\mathcal{N}_i|$, and in the characterization of the steady
state under heterogeneous speeds.

\begin{theorem}\label{th:second}
Consider a team of $N$ fixed-wing agents with dynamics \eqref{eq:dynamics} and
homogeneous speeds, evolving along a circular path $\mathcal{P}$, under
Assumptions~\ref{ass: graph_without_cycles} and \ref{ass:design} and the
separation of time scales explained by Lemma \ref{lem:cascade}. Let the behavior
\eqref{eq:gamma_paramSpeed} be driven by the control input
\eqref{eq:consensus_law} through \eqref{eq:u_phi} for the guiding vector field
\eqref{eq:gvf_normalized}, and let each agent be driven by the heading
controller \eqref{eq:heading_controller}. If the initial parametric positions
satisfy
\begin{equation}\label{eq:ic_algebra}
\mathrm{diam}\big(\theta(0)\big) < \pi ,
\end{equation}
then the team achieves asymptotic coordination, i.e.,
$
\lim_{t \to \infty} z_\theta(t) = 0$ and $\lim_{t \to \infty} \phi(t) = 0.
$
\end{theorem}

\begin{proof}
The proof follows the four steps of Theorem~\ref{th:first}, and we only detail
where the two laws differ.

\emph{Step 1.} Because \eqref{eq:consensus_law} lifts each $z_{ij}$ to
$\mathfrak{s}^1$ separately, rather than multiplying the relative phases on the
group, only the edge-wise branch condition \eqref{eq:branch_edge} is required;
the node-wise condition \eqref{eq:branch_node}, and with it the factor $\Delta$,
does not arise. Hence the admissible set is
$\mathcal{D}':=\{\theta:\mathrm{diam}(\theta)<\pi\}$, which contains $\theta(0)$
by \eqref{eq:ic_algebra}, and on which the control law reads
$u_\theta=\mathrm{sat}(\eta)$ with $\eta:=-kGBz_\theta$, and $G$ as in
\eqref{eq:G_matrix}.

\emph{Step 2.} On $\mathcal{D}'$ the shifted dynamics is
$\dot{\tilde\theta}_i=\mathrm{sat}\big(-k[Bz_\theta]_i/|\mathcal{N}_i|\big)$.
Since $|\mathcal{N}_i|>0$, the degree normalization does not alter the sign of
the argument, and the argument of Step~2 of Theorem~\ref{th:first} applies
verbatim: $\mathrm{diam}(\theta(t))$ is non-increasing and $\mathcal{D}'$ is
forward invariant.

\emph{Step 3.} Proceeding as before, $\dot z_\theta=B^\top u_\theta$ and
$$
\dot{\eta} = -kGB\dot{z}_\theta = -kGBB^\top u_\theta = -kGL\,\mathrm{sat}(\eta)
.
$$
The presence of $G$ requires the \emph{weighted} member of the family introduced
after \eqref{eq:saturation}, namely $c_i=G_{ii}^{-1}=|\mathcal{N}_i|>0$,
$$
V(\eta) = \sum_{i=1}^N
G_{ii}^{-1}\int_0^{\eta_i}\mathrm{sat}(\varsigma)\,\mathrm{d}\varsigma ,
$$
whose derivative is again sign definite,
$$
\dot{V} = \mathrm{sat}(\eta)^\top G^{-1}\dot{\eta} = -k\,\mathrm{sat}(\eta)^\top
L\,\mathrm{sat}(\eta) \leq 0 .
$$
Note that the weighting is what cancels $G$ in $\dot V$; with unit weights the
cross term $\mathrm{sat}(\eta)^\top GL\,\mathrm{sat}(\eta)$ would not be sign
definite, since $G$ and $L$ do not commute in general. LaSalle's invariance
principle then applies as in Theorem~\ref{th:first}, with the orthogonality
relation $\mathbf{1}_N^\top\eta=0$ replaced by its weighted counterpart
\begin{equation}\label{eq:weighted_orth}
\mathbf{1}_N^\top G^{-1}\eta = -k\,\mathbf{1}_N^\top G^{-1}GBz_\theta =
-k\,(\mathbf{1}_N^\top B)z_\theta = 0 ,
\end{equation}
so that $c>0$ would give $\mathbf{1}_N^\top
G^{-1}\eta=\sum_{i}|\mathcal{N}_i|\,\eta_i>0$, contradicting
\eqref{eq:weighted_orth}, and symmetrically for $c<0$. Hence $\eta(t)\to0$ and,
$G$ being invertible, $z_\theta\in\mathrm{Ker}(B)=\{0\}$ by Assumption~\ref{ass:
graph_without_cycles}, i.e., $z_\theta(t)\to0$.

\emph{Step 4.} Identical to Step~4 of Theorem~\ref{th:first}, since the
level-set dynamics \eqref{eq:u_phi} and the behavior \eqref{eq:gamma_paramSpeed}
are unchanged.
\end{proof}

The trade-off between the two control laws \eqref{eq:lie_consensus_law} and
\eqref{eq:consensus_law} originates in the branch conditions
\eqref{eq:branch_edge}--\eqref{eq:branch_node}. The group-based law needs only
one logarithm per node, but it aggregates all discrepancies into a single
product \emph{before} unwrapping, so the sum
$\sum_{j\in\mathcal{N}_i}\theta_{ij}$ must lie in the principal branch; this
costs the factor $\Delta$ in \eqref{eq:ic_lie}, shrinking the region as the
graph gets denser. The algebra-based law lifts each $z_{ij}$ separately, at the
price of one logarithm per neighbor, so only each individual discrepancy must
lie in the principal branch, yielding the larger region \eqref{eq:ic_algebra}.
This gap cannot be closed by tuning: the degree normalization in
\eqref{eq:consensus_law} acts \emph{outside} the logarithm and only rescales the
convergence rate, whereas the wrapping in \eqref{eq:lie_consensus_law} occurs
\emph{inside} it, after aggregation. Once
$\big|\sum_{j\in\mathcal{N}_i}\theta_{ij}\big|\geq\pi$, the map returns the
wrong branch and may push the agent away from consensus, with no gain able to
recover it. Consequently $\mathcal{D}\subset\mathcal{D}'$, strictly whenever
$\Delta\geq2$ and with equality only for $N=2$. Both \eqref{eq:ic_lie} and
\eqref{eq:ic_algebra} are stated via the arc diameter rather than the branch
conditions themselves, which they imply but are not implied by: Step~2 of the
proof of Theorem~\ref{th:first} shows the diameter is non-increasing in closed
loop, so the diameter form is forward invariant, while an individual node sum
need not be. Condition \eqref{eq:ic_algebra}—an initial half-circle spread—is
operationally mild and holds with probability $N2^{1-N}$ for phases drawn
uniformly on $\mathbb{T}$, though not almost surely, since it excludes the
discontinuities of \eqref{eq:consensus_law} at $|\theta_{ij}|=\pi$. In any case,
the region of Theorem~\ref{th:second} is substantially larger than that of
Theorem~\ref{th:first}, which shrinks with the maximum degree.

Both control laws are proportional controllers, and the analysis above assumes
homogeneous speeds. For the remainder of this subsection we focus on
\eqref{eq:consensus_law} owing to its larger region of attraction, and we
examine what happens when the speeds differ. Since the controller is
proportional and the speed mismatch acts as a constant disturbance, a residual
error $\delta_z\in \mathbb{R}^{|\mathcal{E}|}$ is to be expected.

\begin{proposition}\label{prop:steady_state}
Consider a team of $N$ agents with constant but heterogeneous speeds
$s\in\mathbb{R}^N$, applying the behavior \eqref{eq:gamma_paramSpeed} with the
control input \eqref{eq:consensus_law} in \eqref{eq:u_phi} for the guiding
vector field \eqref{eq:gvf_normalized}, under Assumptions \ref{ass:
graph_without_cycles} and \ref{ass:design}, and with
$\mathrm{diam}(\theta(0))<\pi$. Assume that the speed spread is compatible with
the available actuation authority, i.e.,
\begin{equation}\label{eq:sat_inactive}
\Big\|\tfrac{1}{r_0}\,GB\big(B^\top GB\big)^{-1}B^\top s\Big\|_\infty <
\min\{\tau_h,\,|\tau_l|\},
\end{equation}
and that the saturation is inactive along the trajectory. Then the closed loop
admits the unique equilibrium
\begin{equation}\label{eq:delta_z}
\delta_z = \frac{1}{r_0k\kappa}\big(B^\top GB\big)^{-1} B^\top s ,
\end{equation}
to which $z_\theta$ converges exponentially with rate
$k\kappa\,\lambda_{\min}(B^\top GB)$.
\end{proposition}

\begin{proof}
At steady state each agent settles on the deformed circle of radius
$r_0-\lambda_i$ induced by its own behavior $\gamma_i$, and holds it: the
level-set correction with respect to that circle has vanished, so the whole
speed $s_i$ is tangential to it and $\nu_i=s_i$. Note that this is a statement
relative to the \emph{deformed} reference; with respect to the nominal path
$\mathcal{P}$ the agents settle on non-zero level sets $\phi_i$, which is
precisely what makes their parametric velocities equal. The coordination is then
maintained when $\lim_{t\to\infty}\dot{\theta}_{ij} = \dot\theta_i-\dot\theta_j
= \frac{s_i-s_j}{r_0} + u_{\theta_i}-u_{\theta_j} = 0$, i.e., in compact form,
\begin{equation}\label{eq:equation_correctionsystem}
    \frac{1}{r_0}B^\top s+B^\top u_\theta=0 .
\end{equation}
With the saturation inactive, \eqref{eq:consensus_law} reduces to
$u_\theta=-k\kappa GBz_\theta$, so that the closed loop is the linear system
\begin{equation}\label{eq:linear_closed_loop}
    \dot z_\theta = \frac{1}{r_0}B^\top s - k\kappa\,B^\top GB\,z_\theta .
\end{equation}
By Assumption \ref{ass: graph_without_cycles} the graph is acyclic, hence $B$
has full column rank and $B^\top GB\succ0$; the system
\eqref{eq:linear_closed_loop} is therefore exponentially stable with rate
$k\kappa\lambda_{\min}(B^\top GB)$, and its unique equilibrium is obtained by
solving
\begin{equation}\label{eq:corretSpeed2solve}
    \frac{1}{r_0}B^\top s-k\kappa B^\top G B\,\delta_z=0 ,
\end{equation}
which yields \eqref{eq:delta_z}. Substituting \eqref{eq:delta_z} back into the
control law gives the steady-state actuation
\begin{equation}\label{eq:u_star_indep}
u_\theta^{\,\mathrm{eq}}=-k\kappa GB\delta_z=-\tfrac{1}{r_0}GB\big(B^\top
GB\big)^{-1}B^\top s ,
\end{equation}
which is independent of $k$ and $\kappa$; requiring
$\|u_\theta^{\,\mathrm{eq}}\|_\infty$ to lie inside $[\tau_l,\tau_h]$ is exactly
\eqref{eq:sat_inactive}.
\end{proof}

Two consequences of \eqref{eq:u_star_indep} are worth recording, since they are
what makes the gain easy to tune in flight. First, \eqref{eq:sat_inactive} does
\emph{not} depend on $k$ or $\kappa$: it is a compatibility condition between
the spread of the cruising speeds, the reference radius and the saturation
authority, and a gain change cannot make it hold. Second, and for the same
reason, the geometry that the team settles into---the deformed radii
$r_0-\lambda_i$, hence the steady-state level sets---is independent of the gain,
whereas the residual parametric error $\delta_z$ scales as $1/k$. Raising $k$
therefore tightens the formation along the path without altering the circles the
drones end up flying, up to the point where the saturation is reached during the
transient.

This estimated error can be used as a feedforward term in
\eqref{eq:consensus_law} codified in $S^1$, that is, each edge discrepancy
$\delta_{z_{ij}}$ is lifted to the phase $e^{\iota\delta_{z_{ij}}}\in S^1$,
resulting in

\begin{equation}\label{eq:consensuslaw_formation}
    u_{\theta_i}(t) = \mathrm{sat}\!\left(
    -\frac{k}{|\mathcal{N}_i|} \mathrm{Im} \left[
    \sum_{j\in\mathcal{N}_i}\log\!\big(z_{ij}(t)\,e^{\iota\delta_{z_{ij}}}%
    \big)\right]
    \right),
    \forall\, i \in \mathcal{V},
\end{equation}
where the sign is such that the closed loop reads $u_\theta=-k\kappa
GB(z_\theta+\delta_z)$ in the unsaturated branch, whose equilibrium is
$z_\theta=0$ by \eqref{eq:corretSpeed2solve}. This feedforward term restores the
equilibrium at $z_\theta=0$ independently of the agents' individual speeds, by
placing each drone on a different level set so that all parametric speeds match.
Starting from this compensated configuration, a whole family of formations can
then be generated simply by modifying the forward speeds, without touching the
feedforward term.

\begin{corollary}[Formations parametrized by the
speeds]\label{cor:formation_family}
Consider the closed loop of Proposition \ref{prop:steady_state} with the
compensated consensus law \eqref{eq:consensuslaw_formation}, whose feedforward
term is designed for the nominal speeds $s\in\mathbb{R}^N$, so that
$\lim_{t\to\infty}z_\theta=0$. If the speeds are changed to a constant profile
$\hat s\neq s$ while the feedforward compensation is kept unchanged, and if
\eqref{eq:sat_inactive} holds for the new equilibrium, then $z_\theta$ converges
to
\begin{equation}\label{eq:delta_z_star}
\delta_z^*(\hat s) = \frac{1}{r_0 k\kappa}\big(B^\top GB\big)^{-1} B^\top
(\hat{s}-s) ,
\end{equation}
with the corresponding level sets given in closed form by
\begin{equation}\label{eq:phi_star}
\phi_i^*(\hat s) = \Big(1-\frac{\lambda_i^*}{r_0}\Big)^{\!2}-1, \,
\lambda_i^* = \frac{u_{\theta_i}^*\, r_0^2}{\hat s_i + u_{\theta_i}^*\, r_0}, \,
u_\theta^* = -k\kappa GB\,\delta_z^*(\hat s) .
\end{equation}
Consequently, the vector of cruising speeds parametrizes a family of attainable
formations $\digamma^*(\hat s)=\big(\delta_z^*(\hat s),\phi^*(\hat s)\big)$, and
transitions between formations are induced by speed changes alone.
\end{corollary}

\begin{proof}
The feedforward term cancels the contribution of $s$ in
\eqref{eq:linear_closed_loop}, so that under the new speeds the closed loop
reads $\dot z_\theta = \frac{1}{r_0}B^\top(\hat s-s) - k\kappa B^\top
GB\,z_\theta$; the convergence to \eqref{eq:delta_z_star} then follows from
Proposition \ref{prop:steady_state} with $s$ replaced by $\hat s-s$.

For the level sets, evaluate the consensus law at the new equilibrium: under
\eqref{eq:sat_inactive} the saturation is inactive, so $u_\theta^*=-k\kappa
GB\delta_z^*(\hat s)$. As in the proof of Proposition \ref{prop:steady_state},
at equilibrium each agent holds the deformed circle of radius $r_0-\lambda_i^*$
with its full speed tangential to it, so that the cruising speed entering
\eqref{eq:a_for_parametricSpeed} is $\hat s_i$ and
$$
\lambda_i^* = \frac{u_{\theta_i}^*\,r_0^2}{\hat s_i+u_{\theta_i}^*r_0} ,
$$
which is well defined since Assumption \ref{ass:design}(ii) guarantees $\hat
s_i+u_{\theta_i}^*r_0>0$. Finally, $\dot\phi_i=0$ in \eqref{eq:u_phi} gives
$\phi_i^*=\gamma_i(\lambda_i^*)$, and \eqref{eq:gamma_paramSpeed} yields
$$
\phi_i^* = \frac{(\lambda_i^*)^2-2\lambda_i^*r_0}{r_0^2} =
\Big(1-\frac{\lambda_i^*}{r_0}\Big)^{\!2}-1 ,
$$
i.e., $\phi_i^*$ is simply the value that the nominal level-set function
\eqref{eq:ellipse_phi} takes on the circle of radius $r_0-\lambda_i^*$.
\end{proof}

Together, \eqref{eq:delta_z_star} and \eqref{eq:phi_star} determine the
resulting formation entirely from the speed vector and the interaction
graph---the former locates each agent \emph{along} the reference, the latter the
circle it settles on---both computable offline, so the attainable family can be
explored before deployment.

\subsection{Elliptic reference: actuation on the
semi-axes}\label{sec:nonlinParamSpeedControl}

We now design the behavior $\gamma(z_{\theta})$ for the IK-GVF control law
\eqref{eq:u_phi} so that a \emph{linear} modification of the semi-axes of the
reference ellipse induces the required variation of the parametric velocity
$\dot\theta$. This inverts the design of Section \ref{sec:circular}: there, the
actuation was linear in $\dot\theta$ and the resulting radius deviation
\eqref{eq:a_for_parametricSpeed} was a nonlinear function of $u_{\theta_i}$;
here the geometry is deformed linearly and $\dot\theta$ responds nonlinearly.
The circular case with radius actuation is recovered as a corollary at the end
of the subsection.

The deformation of the ellipse is given by the control input $u_{\theta_i}$.
This results in a family of ellipses whose implicit level-set function is given
by
\begin{equation}\label{eq:deformed_ellipse}
    \hat{\phi}(p_i, u_{\theta_i}) = \frac{({}^xp_{i}-{}^xp_c)^2}{(a - k_a
    u_{\theta_i})^2} + \frac{({}^yp_{i}-{}^yp_c)^2}{(b - k_b u_{\theta_i})^2} -
    1=0,
\end{equation}
where $k_a, k_b \in \{0,1\}$ determine which semi-axes are actuated. In
particular, $k_a=1, k_b=0$ actuates the $a$-axis, $k_a=0, k_b=1$ actuates the
$b$-axis, and $k_a=k_b=1$ actuates both. Substituting this expression into the
general control law \eqref{eq:u_phi}, the behavior is defined as
\begin{equation}\label{eq:elipsebehavior}
    u_{\phi}(\phi_i, z_\theta) = \dot{\gamma}_i(z_\theta) - k_e\left(
    \frac{({}^xp_{i}-{}^xp_c)^2}{(a - k_a u_{\theta_i})^2} +
    \frac{({}^yp_{i}-{}^yp_c)^2}{(b - k_b u_{\theta_i})^2} - 1
    \right).
\end{equation}
By comparison with the nominal level-set function, the induced behavior
$\gamma_i(z_\theta)$ can be identified as
\begin{equation}\label{eq:gamma_for_ellipse}
    \gamma_i(z_\theta) = q_{a,i}({}^xp_{i}-{}^xp_c)^2
    + q_{b,i}({}^yp_{i}-{}^yp_c)^2,
\end{equation}
where, to avoid any confusion with the radius deviation $\lambda_i$ of Section
\ref{sec:circular}---a length, whereas the coefficients below have units of
inverse squared length---we write
\begin{equation}\label{eq:q_coeffs}
    q_{a,i} = \frac{1}{a^2} - \frac{1}{(a - k_a u_{\theta_i})^2},
    \qquad
    q_{b,i} = \frac{1}{b^2} - \frac{1}{(b - k_b u_{\theta_i})^2}.
\end{equation}
Differentiating \eqref{eq:gamma_for_ellipse} yields the feedforward term
\begin{align}
    \dot{\gamma}_i(z_\theta) &= \dot{q}_{a,i} ({}^xp_{i} - {}^xp_c)^2
    + 2q_{a,i} ({}^xp_{i} - {}^xp_c)\,{}^xv_{i} \nonumber \\
    &\quad + \dot{q}_{b,i} ({}^yp_{i} - {}^yp_c)^2
    + 2q_{b,i} ({}^yp_{i} - {}^yp_c)\,{}^yv_{i},
\end{align}
where
\begin{equation}
    \dot{q}_{a,i} = -\frac{2k_a \dot{u}_{\theta_i}}{(a - k_a u_{\theta_i})^3},
    \qquad
    \dot{q}_{b,i} = -\frac{2k_b \dot{u}_{\theta_i}}{(b - k_b u_{\theta_i})^3}.
\end{equation}
Note that $q_{a,i}$ and $q_{b,i}$ depend on $u_{\theta_i}$ alone: no tangential
speed enters the design of this section, which is therefore free of the
identification made after \eqref{eq:a_for_parametricSpeed}. Both are strictly
\emph{decreasing} in $u_{\theta_i}$, since shrinking a semi-axis increases the
corresponding reciprocal square. In this parametrization $u_{\theta_i}$ has
units of length, and Assumption \ref{ass:design} reads
\begin{equation}\label{eq:assumption_ellipse}
    \tau_h<\min\{a,b\},
    \qquad
    \max\{a,b\}+|\tau_l|\leq R_{\max}.
\end{equation}
Item (ii) of Assumption \ref{ass:design} is then automatic rather than a
separate condition: for every $u\in[\tau_l,\tau_h]$ with $\tau_h<\min\{a,b\}$
both deformed semi-axes $a-k_au$ and $b-k_bu$ remain strictly positive, so the
drone traverses a non-degenerate ellipse and its parametric progress never
vanishes. Verifying a single inequality is a practical advantage of the
semi-axis parametrization over that of Section \ref{sec:circular}. The bounds
\eqref{eq:gamma_bounds} follow from \eqref{eq:gamma_for_ellipse} together with
the extent of $\Omega$: on it, $\phi\leq\bar\phi$ gives
${}^xp_{ic}^2+{}^yp_{ic}^2\leq\max\{a,b\}^2(1+\bar\phi)$, so that
\begin{equation}\label{eq:gamma_constants_ellipse}
\begin{aligned}
    \gamma_{\max}&\leq\max\{q_a^+,q_b^+\}\,\max\{a,b\}^2(1+\bar\phi),\\
    \gamma_{\min}&\geq\min\{q_a^-,q_b^-\}\,\max\{a,b\}^2(1+\bar\phi),
\end{aligned}
\end{equation}
where, since $q_{a,i}$ and $q_{b,i}$ are decreasing in $u_{\theta_i}$,
$$
q_a^+:=q_{a,i}\big|_{u_{\theta_i}=\tau_l}\geq0,\qquad
q_a^-:=q_{a,i}\big|_{u_{\theta_i}=\tau_h}\leq0,
$$
and analogously for $q_b^\pm$. The constant $\bar{\dot\gamma}$ is obtained in
the same way from \eqref{eq:gamma_for_ellipse} with $|\dot u_{\theta_i}|\leq\dot
u_{\max}$ and $\|\dot p_i\|=s_i$. Unlike \eqref{eq:gamma_constants_circular},
these bounds involve $\bar\phi$, which by \eqref{eq:annulus_cond} depends on
$\gamma_{\max}$; the design chain \eqref{eq:annulus_cond}--\eqref{eq:speed_cond}
therefore closes here as a fixed point, monotone and convergent in a few passes
whenever \eqref{eq:feasibility} holds with margin.

\begin{theorem}\label{th:ellipse}
Consider a team of $N$ fixed-wing agents with dynamics \eqref{eq:dynamics} and
homogeneous speeds, evolving along an elliptic path $\mathcal{P}$, under
Assumptions~\ref{ass: graph_without_cycles} and \ref{ass:design} and the
separation of time scales explained by Lemma \ref{lem:cascade}. Let the behavior
\eqref{eq:gamma_for_ellipse} be driven by the control input
\eqref{eq:consensus_law} through \eqref{eq:u_phi} for the guiding vector field
\eqref{eq:gvf_normalized}, and let each agent be driven by the heading
controller \eqref{eq:heading_controller}. Assume the initial parametric
positions satisfy \eqref{eq:ic_algebra}, and that the coordination is slow with
respect to one lap, i.e.
\begin{equation}\label{eq:timescale}
    \varepsilon_{\mathrm{av}} := \frac{\mathcal{L}(a,b)}{s_i}\,k\kappa
    f'(0)\,\lambda_{\min}(B^\top GB) \ll 1,
\end{equation}
with $f'(0)=\frac{\nu_i}{2}\big(k_a/a^2+k_b/b^2\big)$. Then the lap-averaged
closed loop achieves asymptotic coordination,
\[
\lim_{t \to \infty} \bar z_\theta(t) = 0,
\qquad
\lim_{t \to \infty} \phi(t) = 0,
\]
and the trajectories of \eqref{eq:dynamics} converge to an
$O(\varepsilon_{\mathrm{av}})$ neighbourhood of the coordinated configuration.
\end{theorem}

\begin{proof}
 In the elliptic case ($a \neq b$), the parametric velocity depends explicitly
 on the path parameter. To see this, let $P(\theta,u)$ denote the
 parametrization \eqref{eq:parametrizedElipse} of the \emph{deformed} ellipse
 \eqref{eq:deformed_ellipse}, i.e. \eqref{eq:parametrizedElipse} with the
 semi-axes $a$ and $b$ replaced by $a-k_au$ and $b-k_bu$. A drone flying on its
 deformed reference satisfies $p = P(\theta, u_{\theta})$ at all times, so that
 differentiating along the trajectory gives $\dot p = P_\theta\,\dot\theta +
 P_u\,\dot u$, where the second term collects the motion induced by the
 deformation itself. Solving for $\dot\theta$,
\begin{equation}\label{eq:param_speed_ellipse}
    \dot{\theta} = (P_\theta^\top P_\theta)^{-1}P_\theta^\top(\dot p - P_u \dot
    u) = P_\theta^{\dagger}\,(\dot p - P_u \dot u),
\end{equation}
where $P_\theta = \frac{\partial P}{\partial \theta}$, $P_u = \frac{\partial
P}{\partial u}$, and $\dot p$ is the velocity actually flown; on the reduced
dynamics, i.e., once the behavior error \eqref{eq:egamma} has vanished, $\dot p
= \nu_i E\nabla\hat\phi/\|\nabla\hat\phi\|$ is tangent to the deformed reference
with $\nu_i=s_i$. Since $P_\theta\in\mathbb{R}^2$, the product $P_\theta^\top
P_\theta$ is the scalar $(a-k_au)^2\sin^2\theta+(b-k_bu)^2\cos^2\theta$, which
is nonzero because Assumption \ref{ass:design}(i) keeps both semi-axes positive;
the pseudoinverse $P_\theta^{\dagger}$ is therefore well defined. The
instantaneous parametric velocity \eqref{eq:param_speed_ellipse} depends
explicitly on the path parameter $\theta$, making the effect of the control
input $u_{\theta_i}$ position-dependent. Consequently, modifying the semi-axes
does not guarantee a consistent ordering of the agents' instantaneous parametric
velocities, and local geometric modifications do not by themselves induce
predictable relative motion along the path. To overcome this difficulty we work
with the parametric velocity averaged over one lap.

Let $\mathcal{L}(A,B)$ denote the perimeter of the ellipse with semi-axes
$A,B>0$,
\begin{equation}\label{eq:perimeter}
    \mathcal{L}(A,B)=\int_0^{2\pi}%
    \!\!\sqrt{A^2\sin^2\vartheta+B^2\cos^2\vartheta}\;\mathrm{d}\vartheta
    .
\end{equation}
A drone that holds the deformed reference at a frozen $\bar u_{\theta_i}$
completes one lap in time $\mathcal{L}(a-k_a\bar u_{\theta_i},\,b-k_b\bar
u_{\theta_i})/\nu_i$ and advances its parametric position by exactly $2\pi$ over
that lap. The lap-averaged parametric velocity is therefore
\begin{equation}\label{eq:av_parametric_speed}
    \dot{\bar{\theta}}_i = \frac{2\pi\,\nu_i}{\mathcal{L}\big(a-k_a\bar
    u_{\theta_i},\ b-k_b\bar u_{\theta_i}\big)} = c_e + f(\bar{u}_{\theta_i}),
    \quad c_e:=\frac{2\pi\nu_i}{\mathcal{L}(a,b)},
\end{equation}
so that $f(0)=0$ by construction, with $c_e$ determined by the nominal ellipse
and the cruising speed alone. Two properties of \eqref{eq:av_parametric_speed}
deserve emphasis. First, it is \emph{exact}: no approximation of the elliptic
integral is involved. Second, it is invariant under reparametrization of the
curve, since any smooth parametrization of a closed path advances by one period
per lap; this matters here because the coordination variable $\theta_i$ of
\eqref{eq:theta_map} is the eccentric anomaly of the \emph{nominal} ellipse,
whereas $P(\theta,u)$ parametrizes the \emph{deformed} one, and the two angles
differ pointwise when $a\neq b$. The lap average is the same for both, so
\eqref{eq:av_parametric_speed} is the correct averaged rate for the variable on
which the consensus law acts.

The function $f$ is strictly increasing on the admissible range and consequently
satisfies the sector condition $\bar u\,f(\bar u)>0$ for $\bar u\neq0$. Indeed,
differentiating \eqref{eq:perimeter},
\begin{equation}\label{eq:f_monotone}
    \frac{\partial\mathcal{L}}{\partial
    A}=\int_0^{2\pi}\!\frac{A\sin^2\vartheta}%
    {\sqrt{A^2\sin^2\vartheta+B^2\cos^2\vartheta}}\,\mathrm{d}\vartheta>0
    ,
\end{equation}
and symmetrically for $B$, so the perimeter is strictly increasing in each
semi-axis. Under Assumption \ref{ass:design}(i) both deformed semi-axes stay
positive and at least one of $k_a,k_b$ equals one, hence $\bar
u\mapsto\mathcal{L}(a-k_a\bar u,\,b-k_b\bar u)$ is strictly decreasing and $f$
is strictly increasing with $f(0)=0$. This single argument covers the three
actuation choices $k_a=1,k_b=0$; $k_a=0,k_b=1$; and $k_a=k_b=1$. Note that
monotonicity of the lap length is all that is used here, and a uniform scaling
of any regular closed curve supplies it exactly.

Since the speeds are homogeneous, $c_e$ is common to the team, and the argument
of Step~2 of the proof of Theorem~\ref{th:first} carries over to the averaged
dynamics: for an agent attaining the maximum of the shifted parametric positions
the argument of the saturation is non-positive, so $\bar u_{\theta_i}\leq0$ and,
$f$ being increasing with $f(0)=0$, $f(\bar u_{\theta_i})\leq0$; symmetrically
at the minimum. Hence $\mathcal{D}'$ is forward invariant and the branch
condition \eqref{eq:branch_edge} holds for all $t\geq0$.

Expression \eqref{eq:av_parametric_speed} is derived at a frozen actuation $\bar
u_{\theta_i}$. Since Assumption \ref{ass:design}(ii) keeps $\dot\theta_i>0$, the
parametric position is a valid independent variable, and in this variable the
closed loop is $2\pi$-periodic, i.e., periodic over one lap; under
\eqref{eq:timescale} the consensus action varies slowly over that period, so the
loop is in standard averaging form with small parameter
$\varepsilon_{\mathrm{av}}$ and the dynamics obtained by replacing
\eqref{eq:param_speed_ellipse} with \eqref{eq:av_parametric_speed} is its
averaged system. The argument below establishes asymptotic stability of $\bar
z_\theta=0$ for that averaged system; moreover the stability is locally
exponential, since near the origin the saturation \eqref{eq:saturation} operates
in its linear branch and the averaged dynamics linearizes to $\dot{\bar
z}_\theta=-k\kappa f'(0)B^\top GB\,\bar z_\theta$, which is Hurwitz because
$B^\top GB\succ0$ under Assumption \ref{ass: graph_without_cycles}. The
averaging theorem for exponentially stable averaged dynamics
\cite[Thm.~10.4]{khalil2002nonlinear} then applies on the infinite interval, and
the trajectories of the original system remain within
$O(\varepsilon_{\mathrm{av}})$ of the averaged ones, which is the conclusion
stated.

Through the derivative of the average parametric position we obtain
$\dot{\bar{\theta}}_{ij}=\frac{d}{dt}(\mathrm{Im}(\log{\bar{z}_{ij}}%
))=\dot{\bar{\theta}}_{i}-\dot{\bar{\theta}}_{j}$,
that can be written in compact form as
\begin{equation}
    \dot{\bar{z}}_\theta = B^\top\dot{\bar{\theta}} = B^\top
    f(\bar{u}_{\theta_i})
\end{equation}
We define the auxiliary function $\eta = -kGB\bar{z_{\theta}}$ whose time
derivative is
\begin{equation}
    \dot{\eta}=-kGB\dot{\bar{z}}_\theta= -kGBB^\top
    f(\bar{u}_\theta)=-kGLf(\bar{u}_\theta)
\end{equation} where $L$ is the graph Laplacian. We can write the consensus law
\eqref{eq:consensus_law} in compact form as $\bar{u}_\theta = \mathrm{sat}(-k
GB\bar{z}_{\theta})=\mathrm{sat}(\eta)$, with $G$ as in \eqref{eq:G_matrix}.
Consider the \emph{weighted} Lyapunov function
\begin{equation}\label{eq: lyapunov_coordination}
    V(\eta) = \sum_{i=1}^N G_{ii}^{-1}\int_0^{\eta_i} \mathrm{sat}(\varsigma)\,
    \mathrm{d}\varsigma,
\end{equation}
which is positive definite and radially unbounded since
$G_{ii}^{-1}=|\mathcal{N}_i|>0$ and $\varsigma\,\mathrm{sat}(\varsigma)>0$ for
$\varsigma\neq0$. Its time derivative is
\begin{equation}
    \dot{V} = \mathrm{sat}(\eta)^\top G^{-1}\dot{\eta} =
    -k\,\mathrm{sat}(\eta)^\top L\, f\big(\mathrm{sat}(\eta)\big).
\end{equation}
Since $L=BB^\top$, for any $x\in\mathbb{R}^N$ we have $x^\top L f(x) =
\sum_{(i,j)\in\mathcal{E}}(x_i-x_j)\big(f(x_i)-f(x_j)\big)\geq0$ whenever $f$ is
nondecreasing, which holds by \eqref{eq:f_monotone}; hence $\dot V\leq0$.

By LaSalle's invariance principle the trajectory converges to the largest
invariant set contained in
$\{\mathrm{sat}(\eta)=c\mathbf{1}_N,\ c\in\mathbb{R}\}$. As in the proof of
Theorem~\ref{th:second}, $\mathbf{1}_N^\top G^{-1}\eta = -k(\mathbf{1}_N^\top
B)\bar z_\theta = 0$, so $c>0$ would give $\eta_i>0$ for all $i$ and hence
$\mathbf{1}_N^\top G^{-1}\eta=\sum_i|\mathcal{N}_i|\eta_i>0$, a contradiction;
the case $c<0$ is symmetric. Therefore $c=0$, and since
$\varsigma\,\mathrm{sat}(\varsigma)>0$ for $\varsigma\neq0$ we obtain
$\eta\to0$, hence $\bar z_\theta\in\mathrm{Ker}(B)=\{0\}$ by
Assumption~\ref{ass: graph_without_cycles}, i.e., $\bar z_\theta \to 0$ as $t
\to \infty$, and $z_\theta$ therefore reaches an $O(\varepsilon_{\mathrm{av}})$
neighbourhood of the origin. Finally, $\bar z_\theta\to0$ implies
$u_\theta\to0$, hence $q_{a,i},q_{b,i}\to0$ and $\gamma_i,\dot\gamma_i\to0$ by
\eqref{eq:gamma_for_ellipse}--\eqref{eq:q_coeffs}; the argument at the end of
the proof of Theorem~\ref{th:first} then yields $\phi(t)\to0$, and the tracking
error is accounted for by Lemma~\ref{lem:cascade}.
\end{proof}

\begin{remark}[Onboard evaluation and validity of the
averaging]\label{rem:averaging}
The autopilot need not evaluate \eqref{eq:perimeter} online. Since only the sign
and the monotonicity of $f$ enter the analysis, any strictly decreasing
surrogate of the lap length may be used; the arithmetic mean of the two
semi-axis rates,
$\dot{\bar\theta}_i\approx\frac{\nu_i}{2}\big(\frac{1}{a-k_a\bar
u_{\theta_i}}+\frac{1}{b-k_b\bar u_{\theta_i}}\big)$,
is the choice used in our implementation. It is exact for $a=b$ and
overestimates \eqref{eq:av_parametric_speed} by $5\%$ at $a/b=1.5$, the ratio
flown in Section \ref{sec:experiments}. Being a positive, strictly increasing
reparametrization of the actuation, it leaves Theorem \ref{th:ellipse}
unaffected. The averaging itself replaces the position-dependent rate
\eqref{eq:param_speed_ellipse} by its lap mean, and is legitimate when the
coordination is slow with respect to one lap, as quantified by
\eqref{eq:timescale}: the closed-loop consensus time constant $\big(k\kappa
f'(0)\lambda_{\min}(B^\top GB)\big)^{-1}$ should therefore be checked against
$\mathcal{L}(a,b)/s_i$ at design time.
\end{remark}

Note that the proof above is carried out for the consensus input
\eqref{eq:consensus_law}. If instead \eqref{eq:lie_consensus_law} is used,
asymptotic coordination cannot be guaranteed on the ellipse. With the Lyapunov
function \eqref{eq: lyapunov_coordination} one can still guarantee $\eta\to0$ by
choosing $\eta_i = -\mathrm{Im}\log\big(\prod_{j\in\mathcal{N}_i}z_{ij}\big)$,
which is naturally bounded in $[-\pi,\pi)$. As before, $\eta=0$ when $\bar u=0$;
however, this is no longer the only possibility, since the wrapping of the
logarithm map \eqref{eq:logmap} admits nonzero values $\bar u=1_N c\neq 0$ with
$\bar z_\theta\neq 0$. This is the elliptic counterpart of the trade-off
discussed after Theorem \ref{th:second}, and it is why we focus on
\eqref{eq:consensus_law}. We close the subsection by observing that the circular
reference with actuation on the \emph{radius} is a special case of the above.

\begin{corollary}[Radius modulation on the circle]\label{cor:radius}
Let $a=b=r_0$ and $k_a=k_b=1$ in \eqref{eq:deformed_ellipse}, so that the
actuation deforms the reference into the concentric circle of radius
$r_0-u_{\theta_i}$, and let the hypotheses of Theorem~\ref{th:ellipse} hold.
Then $\lim_{t\to\infty}z_\theta(t)=0$ and $\lim_{t\to\infty}\phi(t)=0$.
Moreover, the conclusion holds for the \emph{instantaneous} dynamics, without
recourse to averaging.
\end{corollary}

\begin{proof}
With $a=b=r_0$ and $k_a=k_b=1$ the deformed path is a circle of radius
$r_0-u_{\theta_i}$, so $\mathcal{L}=2\pi(r_0-u_{\theta_i})$ and
\eqref{eq:av_parametric_speed} gives
$$
\dot{\bar\theta}_i = \frac{2\pi\nu_i}{2\pi(r_0-\bar u_{\theta_i})} =
\frac{\nu_i}{r_0-\bar u_{\theta_i}},
$$
which coincides with the \emph{instantaneous} parametric velocity of a drone
flying at tangential speed $\nu_i$ on that circle, because the rate is now
position independent. The averaging step of Theorem~\ref{th:ellipse} is
therefore exact and $\bar u_{\theta_i}=u_{\theta_i}$; moreover the eccentric
anomalies of the nominal and deformed paths coincide, so no reparametrization is
involved. The sector condition follows from $f(u_{\theta_i}) = \nu_i
u_{\theta_i}/\big(r_0(r_0-u_{\theta_i})\big)$, which satisfies
$u_{\theta_i}f(u_{\theta_i})>0$ for $u_{\theta_i}\neq0$ under
Assumption~\ref{ass:design}(i). Likewise, \eqref{eq:gamma_for_ellipse} reduces
to $\gamma_i = \big(u_{\theta_i}^2-2u_{\theta_i}r_0\big)/r_0^2$ on the deformed
circle, i.e., to \eqref{eq:gamma_paramSpeed} with the radius deviation
$\lambda_i$ replaced by $u_{\theta_i}$ itself. The remainder follows the proof
of Theorem~\ref{th:ellipse}.
\end{proof}

Corollary~\ref{cor:radius} contrasts instructively with
Section~\ref{sec:circular}: there the parametric velocity depends
\emph{linearly} on the consensus action at the price of a nonlinear radius
dependence, whereas here the radius is deformed linearly and the parametric
velocity responds nonlinearly. The two designs accordingly differ in the units
of $u_{\theta_i}$---an angular rate versus a length---explaining the different
gains $k$ used in the experiments.

\section{Formation flights}\label{sec:experiments}

\begin{figure}
    \centering
    \includegraphics[width=0.60\linewidth]{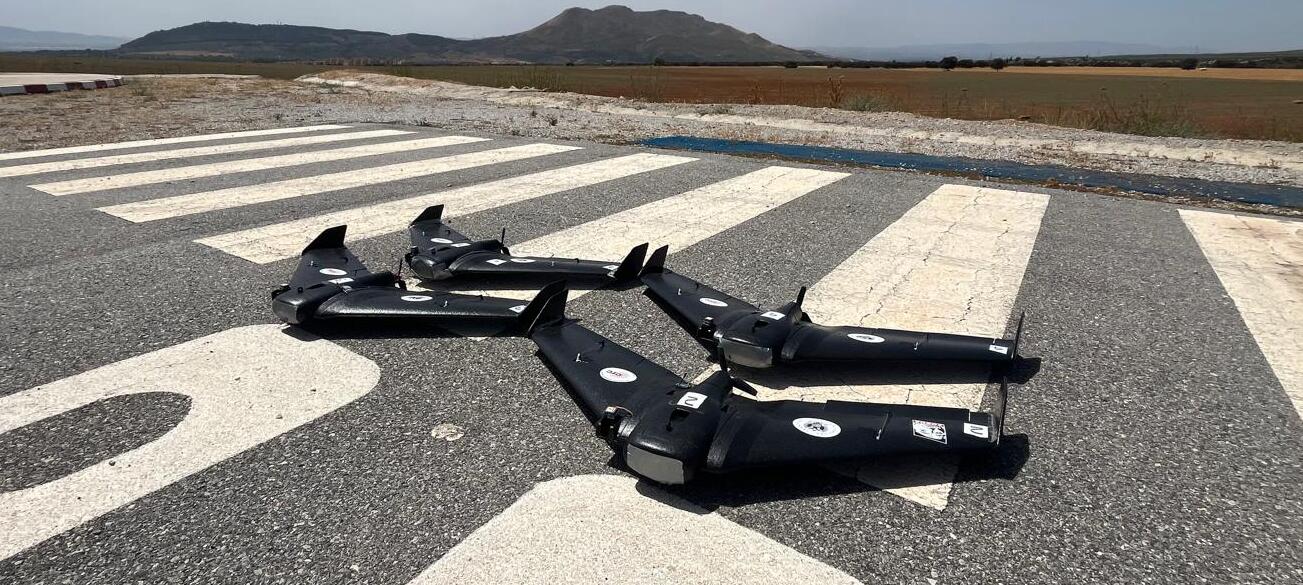}
    \caption{Wings at the \textit{Ciudad de la Alhambra} club in Granada,
    Spain.}
    \label{fig:4sonicimage}
\end{figure}

The fixed-wing drones deployed for the experiments are Sonicmodell AR Wing, EPP
foam flying wings with $0.9$m of wingspan, Figure \ref{fig:4sonicimage},
weighing 650g and cruising at around 16 m/s with up to 25 minutes of endurance
at 50m above ground. Each runs an Apogee flight controller with Paparazzi
firmware, a Ublox Q10N GPS, and an XBee Pro S1 for telemetry and inter-vehicle
communication, paired with a ground station running the Paparazzi Control
Station software \cite{paparazzi2024}.

Two aspects of the implementation are worth reporting, since the guidance law
relies on them. First, as anticipated in Section \ref{sec:preliminaries}, the
coordination objective is planar and the rendezvous configuration places the
drones at the same point of the reference path; the vehicles are therefore
assigned distinct constant altitudes, separated by five meters and regulated by
the low-level autopilot independently of the guidance layer, so that the
horizontal rendezvous is flown safely. Second, each drone broadcasts over the
XBee link the two scalars $u_{\theta_i}$ and $\dot u_{\theta_i}$ every $100$ms,
and hence $\ddot\gamma_i$ is computed in closed form; no numerical
differentiation of the relative phases is performed onboard. The exchange rate
is roughly two orders of magnitude above the bandwidth of the coordination loop,
and a lost packet is handled by holding the last received pair, which perturbs
the feedforward term of \eqref{eq:u_phi} only. The remaining design constants
used in the flights are collected in Table \ref{tab:design}. Its last row is
reported twice: the first value corresponds to the algebra-based law
\eqref{eq:consensus_law}, and the one in parentheses to the group-based law
\eqref{eq:lie_consensus_law}, whose $\dot u_{\max}$ carries the factor
$\Delta=\max_i|\mathcal{N}_i|$ noted after \eqref{eq:gamma_constants_circular};
the flown interaction graph is the path $1\!-\!2\!-\!3\!-\!4$, so $\Delta=2$
there.

\begin{table}[!t]
\caption{Design constants of the rendezvous flights of Figures
\ref{fig:theorem1}--\ref{fig:theorem2} and the resulting offline design chain of
Proposition \ref{prop:no_switching}.}
\label{tab:design}
\centering
\begin{tabular}{llll}
\hline
$r_0$ & $90$\,m & $\mu$ & 0.17 \\
$k_e$ & $0.4$ & $\tau_l,\ \tau_h$ & $-0.03$, $0.05$ rad/s \\
$k_n$ & $1$ & $\kappa$ &  $1$ \\
$k$ & $0.04$ & $R_{\max}$ & $110$m \\
$\bar e_0$ & $0.2$ & $\gamma_{\min},\gamma_{\max}$
\eqref{eq:gamma_constants_circular} & $-0.39$, $0.45$ \\
$\underline\phi,\bar\phi$ \eqref{eq:annulus_cond} & $-0.59$, $0.65$ &
$\underline g=2\sqrt{1+\underline\phi}/r_0$ & $0.0142$m$^{-1}$ \\
$\bar{\dot\gamma}$\eqref{eq:gamma_constants_circular} & $0.063$ ($0.125$) &
$s_i$\eqref{eq:speed_cond} & $16$m/s$>10.0$ ($14.4$) m/s \\
\hline
\end{tabular}
\end{table}

\begin{figure}[!t]
    \centering
    \includegraphics[width=0.89\linewidth]{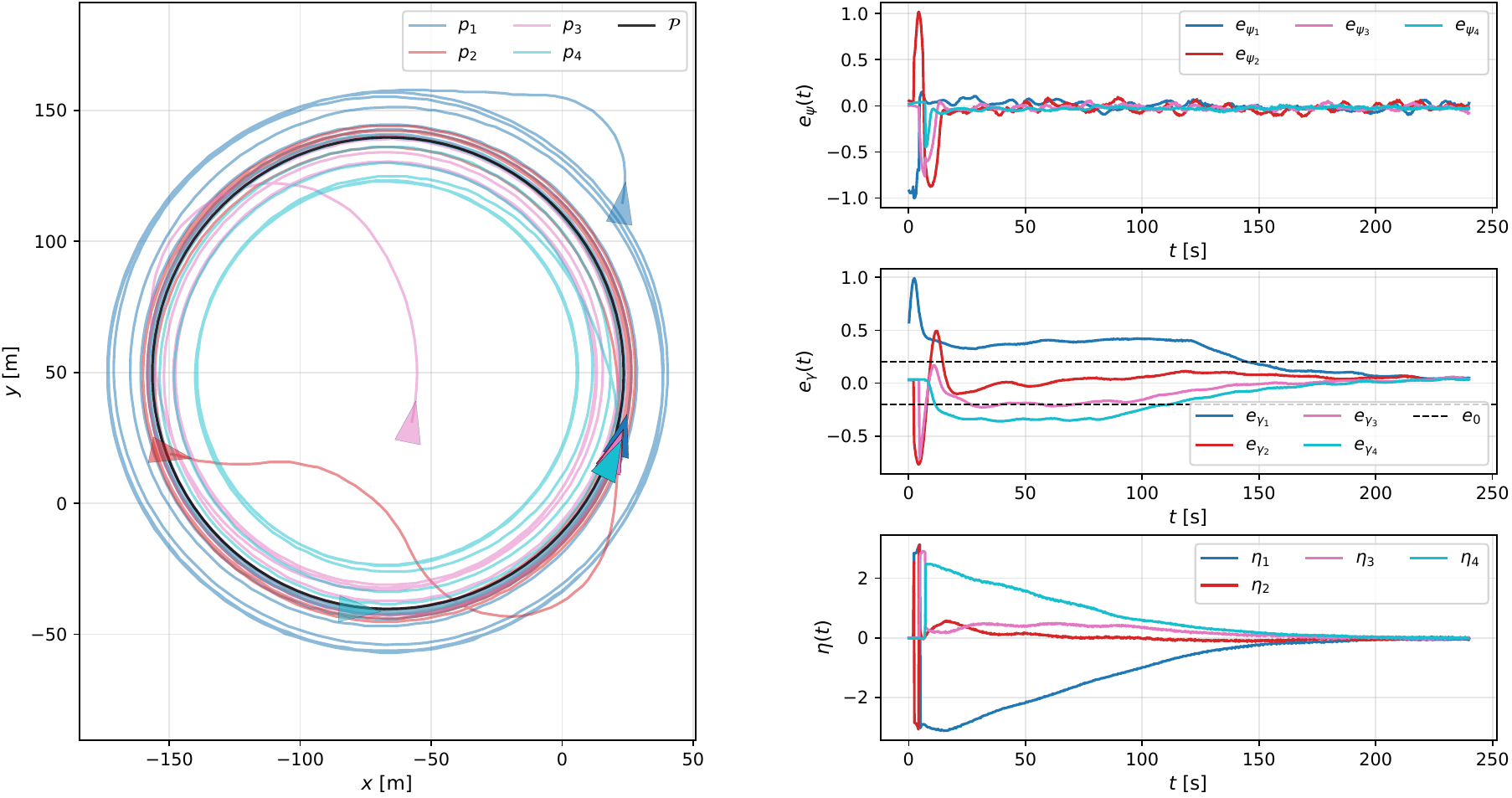}
    \caption{Telemetry data from a team of four drones using the controller
    \eqref{eq:lie_consensus_law}, with parameters $k_n=1$, $k_e=0.4$, and
    $k=0.04$, following a circular path with $r_0=90$m.}
    \label{fig:theorem1}
\end{figure}

\begin{figure}[!t]
    \centering
    \includegraphics[width=0.89\linewidth]{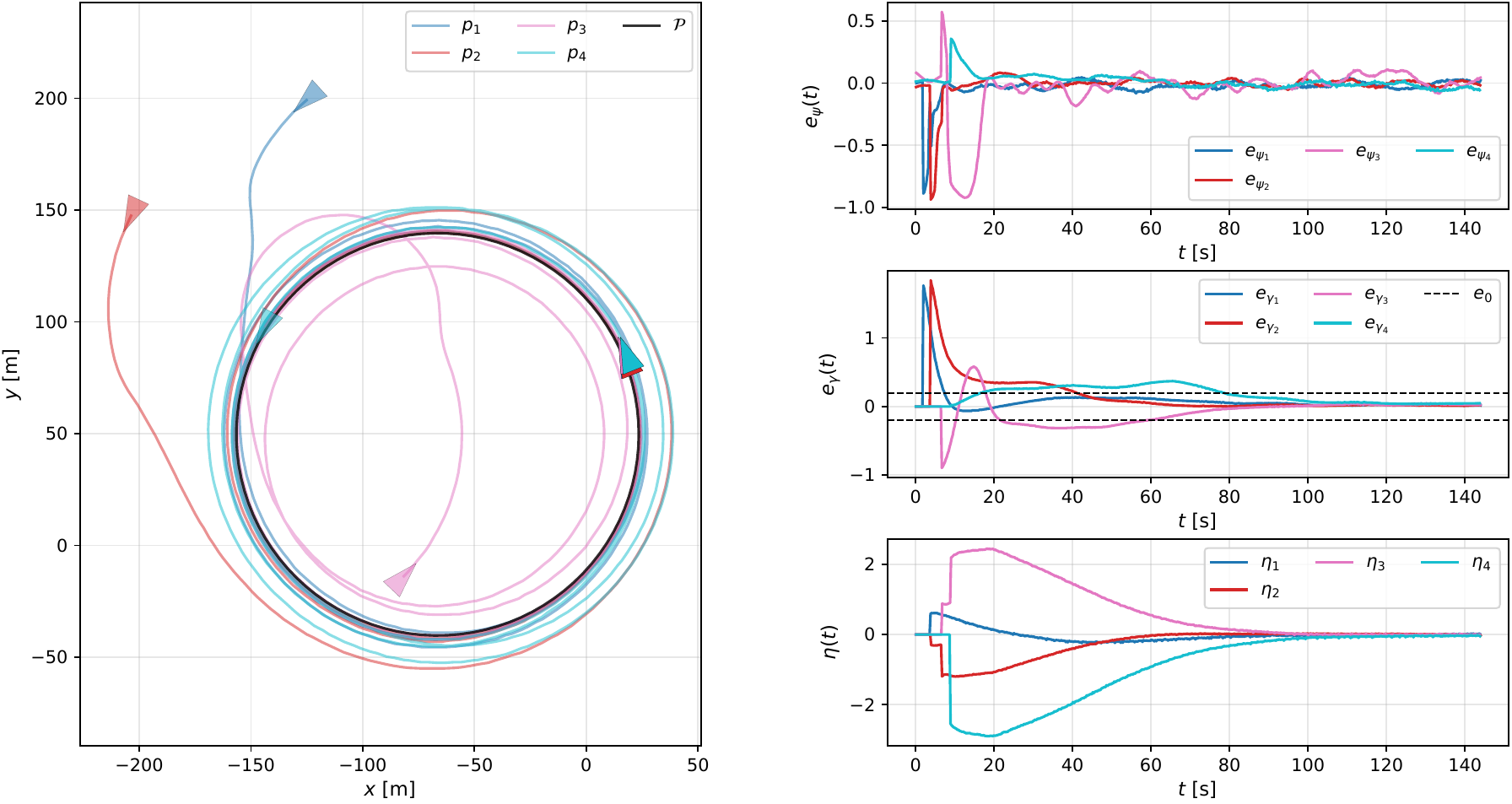}
    \caption{Telemetry data from a team of four drones using the controller
    \eqref{eq:consensus_law}, with parameters $k_n=1$, $k_e=0.4$, and $k=0.04$,
    following a circular path with $r_0=90$m.}
    \label{fig:theorem2}
\end{figure}

\begin{figure}
    \centering
    \includegraphics[width=0.89\linewidth]{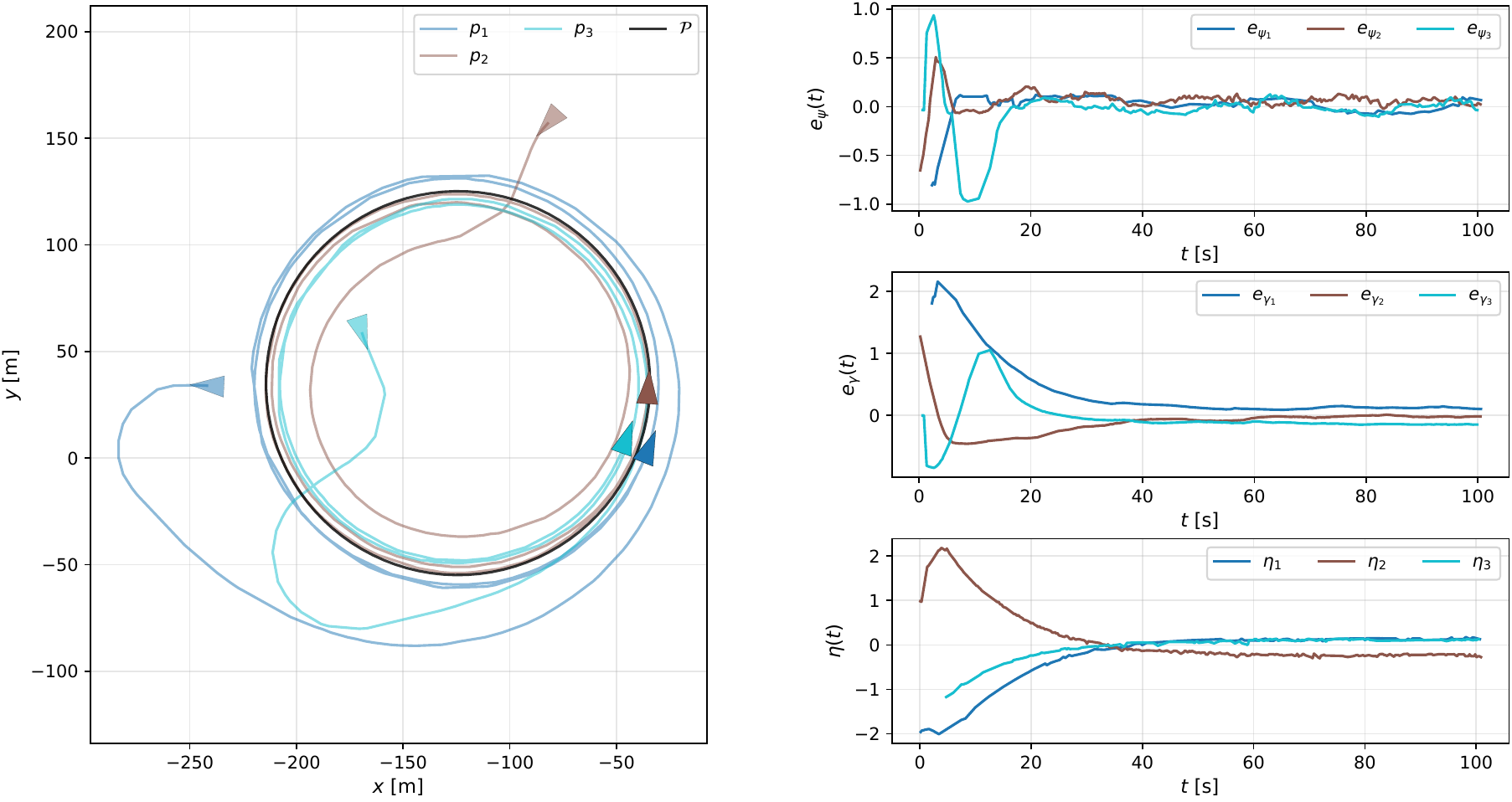}
    \caption{Telemetry data from a team of three drones using the controller
    \eqref{eq:consensus_law}, with parameters $k_n=1$, $k_e=0.4$, and $k=0.04$,
    following a circular path with $r_0=90$m, over a path graph $1\!-\!2\!-\!3$.
    The feedforward term \eqref{eq:consensuslaw_formation} is designed for the
    nominal speeds $s=\begin{bmatrix}16 & 15 & 14\end{bmatrix}^\top$ m/s,
    whereas the team flies at $\hat s=\begin{bmatrix}16 & 14 &
    14\end{bmatrix}^\top$ m/s, so that $\hat s-s$ drives the equilibrium away
    from rendezvous according to Corollary \ref{cor:formation_family}.}
    \label{fig:Corollary1}
\end{figure}

Figures~\ref{fig:theorem1} and~\ref{fig:theorem2} present the results of the
rendezvous problem for circular paths under the control
laws~\eqref{eq:lie_consensus_law} and~\eqref{eq:consensus_law}, respectively.
The left panels illustrate the positions of the fixed-wing drones throughout the
experiment, with the initial and final positions indicated by isosceles
triangles, whose orientation represents the heading of each vehicle. The right
panels show the corresponding heading error $e_\psi$, behavioral error
$e_{\gamma}=\phi-\gamma$, and $\eta$ signals, tracing the cascade of
Lemma~\ref{lem:cascade}: $e_\psi\to0$ first, then $e_\gamma$, then $\eta$, whose
vanishing implies $z_\theta\to0$ as proven in Section~\ref{sec:guidance}. The
same convergence is visible in the left plots of Figures~\ref{fig:theorem1}
and~\ref{fig:theorem2}: the agents start spread along the path and end up flying
close together at their respective altitudes, with the small residual $z_\theta$
attributable to wind-induced speed mismatches, within the scope of
Proposition~\ref{prop:steady_state}. These records also quantify the
identification made after \eqref{eq:a_for_parametricSpeed}. Since
$\|\beta_i\|\leq(k_e|e_\gamma|+|\dot\gamma_i|)/\underline g$ pointwise, the
behavioral error of the right panels bounds the realized tangential speed
through $1-\nu_i/s_i\leq\|\beta_i\|^2/s_i^2$: over the coordinated segment,
where $|e_\gamma|$ and $\dot\gamma_i$ are both negligible, this pointwise bound
places the realized $\nu_i$ within a fraction of a percent of the cruising speed
$s_i$, well inside the conservative envelope $\varepsilon$ of
\eqref{eq:epsilon_def}.

The initial transient is equally instructive. With $\bar e_0=0.2$---the black
dashed line in the $e_\gamma$ panels of Figures~\ref{fig:theorem1}
and~\ref{fig:theorem2}---the chain of Proposition~\ref{prop:no_switching}
returns a required cruising speed of $10.0$m/s for the law
\eqref{eq:consensus_law} and $14.4$m/s for \eqref{eq:lie_consensus_law}, against
the $16$m/s flown. Both flights therefore remain in $\Omega_{b,i}$ throughout:
the switching surface of \eqref{eq:gvf_normalized} is never reached,
$\rho_i\equiv1$, and the $e_\gamma$ records exhibit the monotone decay predicted
by \eqref{eq:egamma_dyn} without excursion beyond the engagement tolerance.
Engaging the law further from the reference would raise $\bar e_0$ towards the
threshold $e_\gamma^\star\approx1.1$ at which $\|\beta_i\|$ meets the speed
budget, placing the acquisition transient in the regime of
Proposition~\ref{prop:outside} instead; the margin is markedly tighter for
\eqref{eq:lie_consensus_law}, whose $\bar{\dot\gamma}$ grows with the maximum
degree.

Figure~\ref{fig:Corollary1} exercises the formation mechanism of
Corollary~\ref{cor:formation_family}. It is important to distinguish the two
quantities plotted on the right. The behavior error $e_\gamma=\phi-\gamma$
converges to zero here exactly as in the rendezvous flights, since it measures
how well each drone tracks its own \emph{deformed} reference, and
\eqref{eq:egamma_dyn} makes that convergence independent of the formation being
commanded. What settles at a non-zero value is the level set itself,
$\phi_i\to\phi_i^*$, i.e., the radius of the circle each drone ends up flying,
together with the relative parametric positions $z_\theta\to\delta_z^*(\hat s)$
in an arrow shape. Both are predicted in closed form by
\eqref{eq:delta_z_star}--\eqref{eq:phi_star} from the speed mismatch $\hat
s-s=[0, -1, 0]^\top$ m/s and the path graph alone. Unlike the flights of Table
\ref{tab:design}, this one was engaged with $|e_\gamma|$ initially above the
threshold $e_\gamma^\star$, so its acquisition transient falls in the regime of
Proposition~\ref{prop:outside}: the region is left in finite time with the
level-set dynamics slowed but not reversed, and the steady-state prediction is
unaffected.

\begin{figure}
    \centering
    \includegraphics[width=0.89\linewidth]{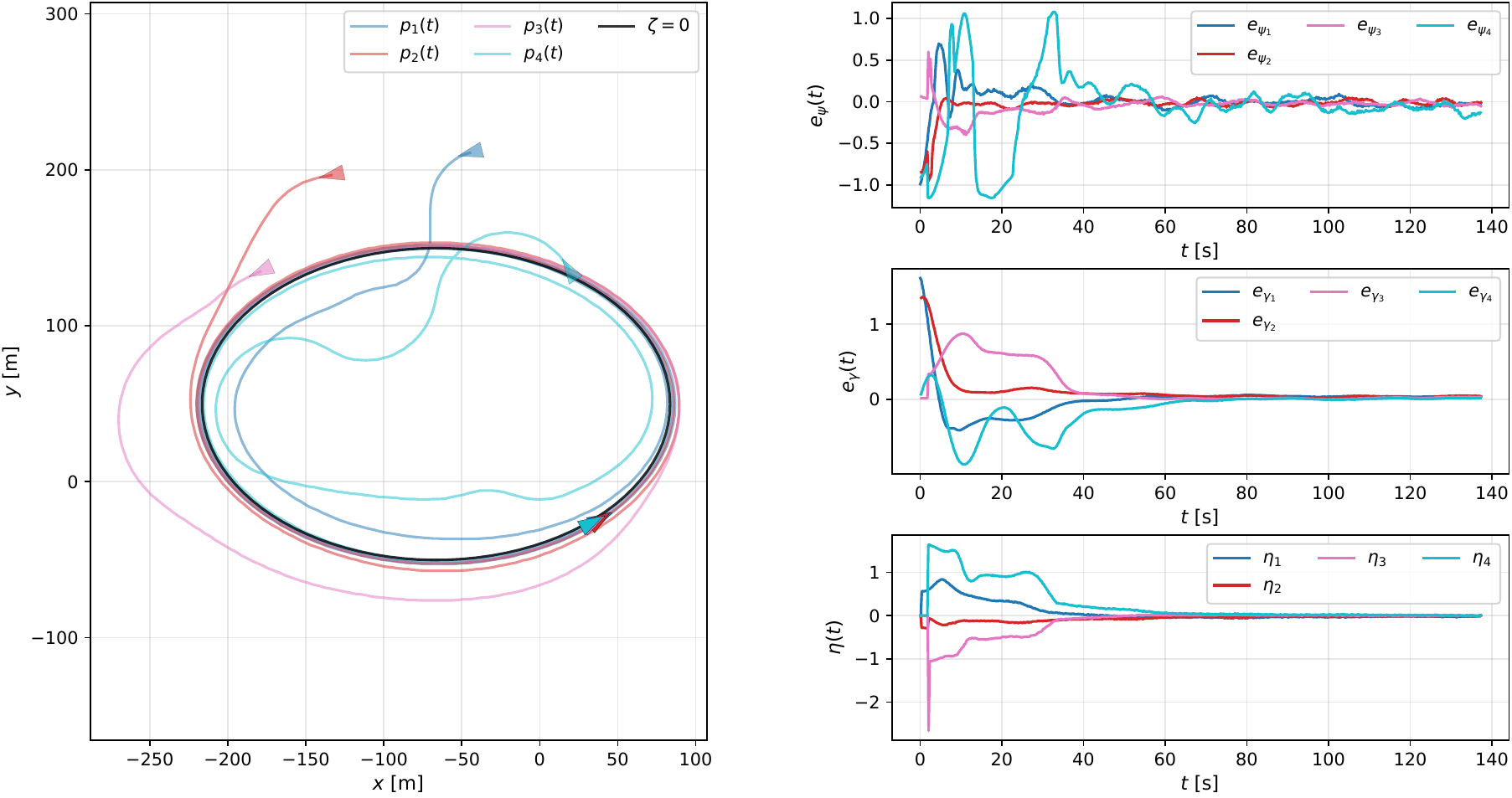}
    \caption{Telemetry data from a team of four drones using the controller
    \eqref{eq:consensus_law}, with parameters $k_n=1$, $k_e=0.4$, $k=35$ and
    acting in both semi-axes, $k_a = k_b = 1$, following an elliptical path with
    $a=150$m and $b=100$m.}
    \label{fig:theorem3}
\end{figure}

Figure~\ref{fig:theorem3} presents the results obtained when
\eqref{eq:consensus_law} is applied to an elliptical path with the prescribed
behavior given by~\eqref{eq:elipsebehavior}. As in the circular-path
experiments, the results exhibit the cascade behavior established in
Lemma~\ref{lem:cascade}. In particular, the heading and behavioral errors
converge to zero, followed by the convergence of $\eta$, indicating that the
agents achieve the desired rendezvous behavior while remaining close to their
neighbors. With $a=150$m, $b=100$m and $s_i=16$m/s, one lap takes
$\mathcal{L}(a,b)/s_i\approx50$s, comparable to the coordination time constant
of Remark~\ref{rem:averaging}: with $k=35$ and $\lambda_{\min}(B^\top GB)=0.5$
for the flown path graph, \eqref{eq:timescale} evaluates to
$\varepsilon_{\mathrm{av}}\approx1.0$, so the averaged model is at the edge of
its validity and the agreement with Theorem~\ref{th:ellipse} should be read
accordingly.

\section{Conclusions}\label{sec:conclusions}

We addressed the coordination of fixed-wing drones cruising at a fixed cruise
throttle by regulating the parametric velocity through the geometry of the
tracked path rather than the speed itself. Casting the consensus action as an
IK-GVF behavior makes its effect on the parametric velocity a design choice,
yielding coordination by heading control alone. We proposed three such
behaviors, two saturated consensus laws on $S^1$ trading computational cost
against freedom from undesired equilibria, and an offline-checkable design
procedure. Heterogeneous speeds were characterized in closed form as either
compensable or exploitable, so the vector of cruise speeds parametrizes a family
of attainable formations, validated in outdoor flights. One direction remains
open, generic paths. Convexity plays no role in the analysis. Our framework
needs the level sets of $\phi$ to be dilations of $\mathcal{P}$ about $p_c$,
making \eqref{eq:theta_map} level-set independent---true for any star-shaped
path, including non-convex ones.

\bibliographystyle{IEEEtran}
\bibliography{mybibfile}

\end{document}